\documentclass[11pt]{article}
\usepackage[margin=1in]{geometry}
\usepackage{iftex}
\ifPDFTeX  %
  \usepackage[T1]{fontenc}
  \usepackage{lmodern}
\else
  \usepackage{fontspec}
\fi
\usepackage{microtype}
\usepackage{amsmath,amssymb}
\usepackage{booktabs}
\usepackage{graphicx}
\usepackage{xcolor}
\usepackage{xurl}
\usepackage{enumitem}
\usepackage{tikz}
\usetikzlibrary{positioning,arrows.meta,fit}
\usepackage[round,authoryear]{natbib}
\usepackage[colorlinks=true,linkcolor=blue!50!black,citecolor=blue!50!black,urlcolor=blue!50!black]{hyperref}

\newcommand{\cond}[1]{\texttt{#1}}
\newcommand{\releaseurl}{\url{https://github.com/aidanandrews22/why-looking-again-works}}
\title{Why Looking Again Works:\\A Causal Audit of Training-Free Visual Tool Use}
\ifdefined\anonymous  %
  \author{Anonymous authors}
  \renewcommand{\releaseurl}{[anonymized for review]}
\else
  \author{Aidan Andrews\\University of Illinois Urbana-Champaign\\\texttt{aidansa2@illinois.edu}}
\fi
\date{}

\begin{document}
\maketitle

\begin{abstract}
Letting a vision-language model crop the image and look again often raises its accuracy, but a tool call changes more than the pixels: the model writes a query, may get text back, and takes an extra turn. Some audits of \emph{trained} tool-use agents find the returned pixels largely redundant. We ask what carries the gain in a \emph{training-free} pipeline, where a planner VLM asks a separate grounding model for a region and gets the crop back, and then why. Our method is frozen replay: the planner's history up to its tool call is fixed, and only what the tool returns changes. All hypotheses and primary analyses were preregistered.

On 85 held-out V$^*$ attribute questions, the crop raised a Gemma-4-31B planner from 0.53, with the full image returned again, to 0.79; a shifted crop and a black image gave no gain over answering directly. A replication on ZoomBench and TreeBench (1,181 items) with three planners and two grounders finds the same on ZoomBench: the crop's pixels beat the full image by 7--17 points for every planner, while the planner's call text and the grounder's text add nothing. In checks added after these results, replaying Qwen3.8's short pre-call reasoning adds no accuracy, and a non-Qwen grounder keeps the gain but shrinks it to 4--5 points. On TreeBench the effect is small and not established.

Study~3 splits the crop's ZoomBench gain into a pointer, clutter removal, compaction (the target filling the frame) and pixel information. In every arm, compaction is the largest share: the same pixel information, enlarged to fill the frame, recovers 7--15 points. The crop's extra detail adds nothing, and raising Gemma's visual budget fourfold does not shrink the gap. Inside Qwen2.5-VL-7B, isolating or steering the language model's attention to the target does little, while target tokens encoded without their surround add 3.6--4.8 points over shifted ones, which points to the vision encoder.
\end{abstract}

\section{Introduction}
\label{sec:intro}

A popular way to help vision-language models (VLMs) with small visual details is to let them look again: the model names a region, a tool crops it, and the crop comes back as a new image. This ``thinking with images'' pattern appears both as trained behavior \citep{wu2023vstar,zheng2025deepeyes} and as training-free pipelines that pair a general planner with a separate grounding model or detector \citep{li2026deepscan,popa2026qguide}. Accuracy often goes up. It is less clear why.

A tool call changes four things at once. The model receives new pixels. It also writes a call that names what it is looking for, which can carry its own guess about the answer. The grounding tool may return text, such as a label or box coordinates, that leaks the answer. And the model gets an extra turn and another look at the image. Only the first is visual evidence in the usual sense. If the gain comes from the others, ``looking again'' is a misleading description of what the system does.

For trained tool-use models, several audits find that the returned pixels matter less than assumed. TextCall \citep{shao2026textcall} replaces every returned image with the text \texttt{[Image output skipped]} and finds that the call-time text scaffold (the model's reasoning and its crop code) carries most of the signal. Related audits report small visual effects next to textual ones \citep{liu2025faithfulness} and no consistent gain from the returned result \citep{guo2026withtools}. The picture among trained models is not uniform: the Illusion of Visual Tool-Use \citep{wang2026illusion} finds many calls made ``without looking'', yet corrupting every returned observation barely moves DeepEyes and Thyme while it collapses the accuracy of Mini-o3 and Qwen3-VL, which often respond with further calls, frequently until the call budget runs out. Training-free pipelines are a different case: the planner is not fine-tuned for this tool or pipeline, and the evidence comes from a separate model whose output the planner cannot shape.

We ask what carries the gain in a training-free planner+grounder pipeline. Our method is \emph{frozen replay}. For each item, the planner issues one localization call and the grounder returns a box; this history is then fixed. In every condition the planner answers from the same history, and only what the tool returns changes: the selected crop; the full image again, at the crop's dimensions; a same-size crop shifted away from the target; a black image; or no image at all, with only the call text, the grounder's label, or its box. If the pixels carry the gain, only the selected crop should help. If another look is enough, the full image should help as much; if generic zoom is, the shifted crop; and if the text is, the text-only returns. Among the image conditions the history is identical, so any difference between them is caused by the returned image. The text-only conditions share the pre-call history but differ in structure after it (\S\ref{sec:method}).

Once the pixels are shown to carry the gain, the next question is why. A crop does several things to the image: it points at one object, removes the surrounding clutter, makes the target fill the frame, and, when the target was too small for the model's visual budget, adds detail the full image lost. Only the last is new information. Study~3 builds an image for each of these steps from the ground-truth box and replays the same frozen history with each. This splits the gain among the factors within one planner, at two visual budgets of the same model, and inside one open model.

All hypotheses and primary analyses were preregistered: hypotheses, decision rules, item sets, seeds and compute caps were fixed in a locked plan, with a recorded digest, before any held-out or main-phase call. Deviations are disclosed (Appendix~\ref{app:deviations} and \S\ref{sec:study3}), among them one cap raised mid-run in Study~2, and analyses added later are labelled post hoc. Negative and positive outcomes are reported alike.

\paragraph{Contributions.}
\begin{enumerate}[nosep]
  \item \textbf{A frozen-replay protocol} for training-free planner+grounder pipelines over image crops (\S\ref{sec:method}). It adds controls that prior audits lack (\S\ref{sec:related}): a duplicate-full-image return, which separates ``another look'' from ``new pixels''; box-only and label-only returns from the grounder, the tool's text channels (the label turns out to echo the planner's own query); and a 2$\times$2 tiling control inside the replay. It also uses shifted, black and oracle crops, as earlier audits of trained agents do.
  \item \textbf{The selected crop's pixels carry the gain} (Study~1, \S\ref{sec:study1}). On 85 held-out V$^*$ attribute questions they cause a 26--33 point gain, while the extra turn, a duplicate look, a shifted crop and a black image add nothing. There is no effect on relative-position questions.
  \item \textbf{The result replicates on ZoomBench but is not established on TreeBench} (Study~2, \S\ref{sec:study2}). In a prospective replication with three planners, whose visual budgets range from about 0.65 megapixels per image to native resolution, and two grounders, the returned crop's pixels cause a 7--17 point gain on ZoomBench for every planner. The planner's call text adds nothing for two planners and slightly hurts the third, and the grounder's box coordinates add nothing. A grounded crop beats a 2$\times$2 tiling, though the tiles magnify far less. Whether the gain shrinks for a planner that sees native resolution is unresolved: the registered estimand says no, but it rests on a confounded control. On TreeBench the effect is small and mostly not established.
  \item \textbf{The planner's reasoning does not explain the gain; a non-Qwen grounder shrinks it} (Study~2b, \S\ref{sec:study2b}, added after Study~2's results). Replaying Qwen3.8's short pre-call reasoning as visible text adds no accuracy, and the oracle crop still adds 12.8 points on top of it (one planner, one benchmark). With Florence-2, a non-Qwen grounder, the crop's ZoomBench gain stays positive, but two of its three contrasts fall below the 5-point threshold, and on TreeBench Florence-2's often-wrong crops do worse than an empty image.
  \item \textbf{The crop helps mainly because the target fills the frame} (Study~3, \S\ref{sec:study3}). A preregistered decomposition of the crop's ZoomBench gain, for three planners and for Gemma at 280 and 1,120 visual tokens, with a white-box arm on Qwen2.5-VL-7B, finds that compaction is the largest share of the gain in every arm (+7.0 to +15.4 points), and all of it for Gemma at 280 tokens. For the planners, the crop's extra detail adds nothing, and is 2.6 points worse at Gemma's default budget (inconclusive by rule). Pointer and clutter are small, and for Qwen3.8 they depend on the order of the decomposition. A fourfold budget does not shrink the gap. Inside Qwen2.5-VL-7B, isolating or steering the target in the language model does little, while target tokens encoded without their surround beat shifted ones by a few points.
\end{enumerate}

\section{Related work}
\label{sec:related}

\paragraph{Looking again at image regions.}
Re-inspecting a region is an established way to recover small details. V$^*$ \citep{wu2023vstar} uses LLM-guided visual search over high-resolution images and introduced the benchmark used in Study~1. Visual CoT \citep{shao2024visualcot} and Argus \citep{man2025argus} train models to ground intermediate reasoning in boxes and to re-encode the selected regions. DeepEyes \citep{zheng2025deepeyes} trains crop calls with reinforcement learning. Zooming without Zooming \citep{wei2026zwz} distills region-level perception back into a single pass and releases ZoomBench, our primary benchmark. TreeBench \citep{wang2025treebench} evaluates traceable, box-grounded reasoning.

Training-free systems compose a general model with tools or search. Some pair a planner with separate vision experts or grounders: ViperGPT \citep{suris2023vipergpt}, MM-REACT \citep{yang2023mmreact}, Visual Sketchpad \citep{hu2024sketchpad}, DyFo \citep{li2025dyfo}, CVSearch \citep{li2026cvsearch} (SAM~3 proposals, with scanning as the fallback), ScreenSeekeR in ScreenSpot-Pro \citep{li2025screenspotpro} (a GPT-4o planner with an OS-Atlas-7B grounder), Look on Demand \citep{zhang2026lookondemand}, DeepScan \citep{li2026deepscan}, Q-Guide \citep{popa2026qguide}, VPS \citep{tao2026vps} (parallel tile-reading VLM sub-agents, by default a same-size model), ECP \citep{lee2025ecp} (whose localizer and predictor can be different models), LazyMCoT \citep{wang2026lazymcot} (SAM3 boxes, with a small trained router deciding when to ground), GroundingAgent \citep{luo2025groundingagent} (a detector, a captioner and an LLM, for referring-expression grounding rather than VQA) and RAP \citep{wang2025rap} (a separate VisRAG retriever picks crops, which are reassembled for the MLLM). Others have a single model zoom over its own image: ZoomEye \citep{shen2024zoomeye}, Zoom-Refine \citep{yu2025zoomrefine}, DC$^2$ \citep{wang2024dc2}, ActiveScope \citep{wang2026activescope}, Entropy-Gradient Grounding \citep{gropl2026entropygrad}, BVS \citep{li2026bvs} and LOCI \citep{bousselham2026loci}, whose locator and critic are one model with two prompts. Set-of-Mark prompting \citep{yang2023som} shows that marks drawn on the image can improve grounding. These methods report gains (MM-REACT only qualitatively); none decomposes a returned crop's effect into its parts.

\paragraph{Audits of visual tool use.}
Most audits study models trained to call tools, and most find that the returned pixels matter less than assumed. TextCall \citep{shao2026textcall} replaces returned images with \texttt{[Image output skipped]} during training and at test time; a text-only judge given the question and the call scaffold (the first reasoning block and crop code of DeepEyes~V2 training trajectories) nearly matches one given the image (73.1\% vs.\ 73.5\%). On the Faithfulness of Visual Thinking \citep{liu2025faithfulness} perturbs DeepEyes and Pixel-Reasoner trajectories with mislocalized crops (IoU $<0.1$), noise and ground-truth masking, and on V$^*$ finds the visual effect small next to the textual one ($-1.05$ vs.\ $-13.09$ for DeepEyes). With Tools or Because of Tools? \citep{guo2026withtools} edits Thyme and DeepEyesV2 trajectories into a format-only version (the call kept, the result emptied) and a result-only version; the full loop does not consistently beat either; on TreeBench it beats both for DeepEyesV2 (41.5 vs.\ 39.0 and 34.1) but neither for Thyme (38.8 vs.\ 39.3 and 39.3). MED \citep{ma2026med} splits the gains of vision tool-use reinforcement learning into intrinsic and tool-induced parts and finds that the gains are mostly intrinsic and that training teaches the model to coexist with the tool rather than master it, and CodeV \citep{hou2025codev} reports that perturbing returned images changes few final answers in trained agents. CounterCredit \citep{peng2026countercredit} stops trained trajectories at their first tool call and elicits answers from the cached prefix with the call removed, a random same-size patch, or the real crop, against the full rollout.

Oracle crops inside a replay are not new. Reframe \citep{yuan2026reframe} (App.~C.2) swaps ground-truth crops, random crops and blank images into a fixed context for trained agents, and LFPC \citep{zhao2026lfpc} (Sec.~3) swaps ground-truth crops and noise into their returns. LOCI \citep{bousselham2026loci}, a training-free method, gives Gemini 2.5 Pro ground-truth crops and their coordinates with the full image in a direct prompt, outside its locator--critic loop (V$^*$ 83.8 to 98.2). VisualNeedle \citep{chen2026visualneedle} replaces each crop returned to nine commercial and open-weight models with a black image of the same size; on V$^*$, accuracy stays at 76--87\%, against 92--97\% with real crops (their Tab.~3). SEER \citep{liu2026seer} is training-free and by default grounds with the answering model itself (a separate grounder only in its transfer runs); it compares matched evidence states, including oracle markers and box coordinates as text, for spatial-relation classification, outside an agent loop. Oracle crops also appear as probes in ViCrop \citep{zhang2025vicrop}, and oracle, distractor and random crops in FOVEA \citep{liu2026fovea} and Look Where It Counts \citep{tiwari2026lookwhere}.

Two probes outside tool use ask a related question: does the model read all of its input? TVC \citep{sun2025tvc} finds that removing the image midway through long chain-of-thought math reasoning costs about 2\% on MathVista-Hard, against about 20\% when it is removed early (their Sec.~2.1). Ask Twice, Look Twice \citep{abhinandan2026asktwice} shows with attention knockout that the answer barely reads a question placed before the image.

The picture is not uniform. The Illusion of Visual Tool-Use \citep{wang2026illusion} audits six released thinking-with-images models with their official tools, among them Qwen3-VL Instruct, whose post-training includes tool-integrated reinforcement learning \citep{bai2025qwen3vl}. ``Calling without looking'' is common, most clearly in DeepEyes but also in most Qwen3-VL-8B rollouts on V$^*$ (their Tab.~4). Yet corrupting every returned observation barely changes DeepEyes and Thyme, while it drops Qwen3-VL-8B's V$^*$ accuracy from 91.1 to 30.4 and Mini-o3's from 87.8 to 23.6 (their Tab.~2). Many of those corrupted rollouts hit the tool-call limit (59\% for Qwen3-VL-8B); forcing an answer there recovers Qwen3-VL-8B to 73.0, still 18 points below its clean accuracy (their Tab.~11). Pixel dependence in released tool-using models has therefore been reported before, and our results agree with it.

\paragraph{Heterogeneous loops.}
CARVE \citep{alhamidi2026carve} is the closest structural precedent. It runs a matched counterfactual replay in a frozen video agent (a planner with a temporal grounder and a Qwen2.5-VL-7B renderer), comparing destroyed evidence against a sham re-rendering of the same evidence. It audits a released VideoExplorer-style agent (VideoExplorer fine-tunes its planner), and its evidence reaches the planner through the renderer rather than as image crops. Aphanta \citep{xu2026aphanta} compares direct reasoning, a real image edit and an idealized reference image in an MLLM--editor--MLLM pipeline, and names sham images and call-without-return controls as missing. We run those controls.

\paragraph{What is new here.}
Our replay freezes the same cut as the step-level analyses of \citet{wang2026illusion} and \citet{peng2026countercredit}: everything before the tool call. No thought produced after an observation is replayed. \citet{wang2026illusion} argue that replaying post-observation thoughts leaks information from clean observations, an argument that does not apply to a pre-call cut.

As far as we found (searches of arXiv, Semantic Scholar and the web through 11 November 2026), no prior work applies counterfactual returns to a training-free planner+grounder loop over \emph{image crops from a spatial grounder}. Within that setting, three controls are new: a duplicate-full-image return, related to CARVE's sham re-rendering \citep{alhamidi2026carve}; grounder label-only and box-only returns inside the loop; and a 2$\times$2 tiling control inside the replay, in which every quarter of the image is returned (at about 1.1$\times$ magnification, so it does not test zooming everywhere at the crop's magnification). Shifted crops, oracle crops and corrupted-return audits are not new, and we cite them above.

For Study~3 (searches through 15 November 2026) we claim less. New are a preregistered four-factor decomposition, with an order-dependence check, in a replayed training-free planner+grounder loop on VQA, applied across planners and within-model budgets; and the encoder-patching intervention. Not new are the finding that enlargement without new detail can carry a zoom's gain, which \citet{shi2026smallobjects} report for one model in detection, and a degraded-crop control or a budget manipulation in themselves.

\paragraph{Resolution and the visual budget.}
Whether a crop helps depends on how many pixels the model sees in the first place. \citet{zhang2026sinks} report that a training-free re-look crop gains about 3 points for Qwen3-VL, the family with the largest image budget among those they test, against about 7 for Gemma-4-12B and InternVL3.5. \citet{hu2026answerknows} find that the gain from zooming rises with the ratio of native to encoded pixels. LFPC \citep{zhao2026lfpc} varies the full image's budget between 16k and 1k visual tokens for trained agents: on V$^*$ at 16k tokens the ground-truth crop barely beats noise for DeepEyes (87.5 vs.\ 85.4) and beats it by 7 points for CoF-sft (89.0 vs.\ 82.2), and at 1k tokens the gap grows for CoF-sft (83.8 vs.\ 68.1) but not for DeepEyes (77.5 vs.\ 74.8). \citet{liu2025hide} argue that at native resolution cropping helps mainly by removing background clutter; under a 512-token cap, however, their base model's V$^*$ accuracy falls to 59.7 (their Tab.~11), so resolution matters at low budgets. Study~2's H13 tests this moderator across planners in a tool pipeline, and Study~3 varies the budget within one model.

\paragraph{Why cropping helps.}
Several accounts compete. On the \emph{clutter} account, \citet{liu2025hide} find that upscaling the whole image does not help even when the target reaches its zoomed size, while masking the background at fixed resolution does; they conclude that cropping works by removing semantic clutter and cutting token load. On the \emph{size} account, \citet{shi2026smallobjects} separate a crop's effects one step at a time inside a zoom agent for small-object detection. For GPT-5.6, enlarging crops cut from the low-resolution overview, which adds no new information, raises F1 by 0.11 [0.02, 0.26], and native pixels add 0.01; for Claude Sonnet 5.5, only native pixels give a gain whose interval excludes zero. On the \emph{information} account, \citet{hu2026answerknows} bound the pixel density a zoom adds by the ratio of native to encoded pixels and find that the accuracy gain rises with that ratio, also when only the budget changes. On the \emph{focus} account, Vision-OPD \citep{yuan2026visionopd} reports that evidence-centred crops beat full images on ZoomBench by 18--22 points and attributes this to focus rather than recognition, without a control that separates the two; and attention-guided warping \citep{dalal2025attwarp}, which enlarges attended regions without discarding pixels, compares favorably with background masking, marks and cropping.

Study~3 tests these accounts against one another. It decomposes the oracle crop's gain into pointer, clutter, compaction and information, in a fixed-prefix replay of a training-free tool loop. Its \cond{crop\_lowres} control is the VQA analogue of \citeauthor{shi2026smallobjects}'s enlarged overview crop, with the degradation matched per item to one planner's encoding of the full image.

\paragraph{Where small details are lost inside the model.}
Attention to the evidence region is similar for correct and wrong answers \citep{zhang2025vicrop,liu2025seeingnotbelieving}. Raising text-to-target attention corrects some errors \citep{veikherman2026encoded}, while redistributing sink attention onto the image leaves accuracy flat \citep{zhang2026sinks}. Keeping only the ground-truth region's tokens at an intermediate layer can help \citep{mao2026thinkingonce}. Probing studies place the bottleneck in the language model's use of visual features \citep{fu2025hidden,veikherman2026encoded}, and token ablation, attention knockout and causal mediation analysis trace object information through the visual tokens and a few heads \citep{schaumloffel2026mechanisms}. Part~B of Study~3 adds a different intervention: it patches the target's tokens, encoded without their surround, into the full-image pass.

\section{Frozen replay}
\label{sec:method}

\paragraph{Pipeline.}
A planner VLM receives a question and an image. It has one tool, \nolinkurl{extract_roi_single_pass} (Appendix~\ref{app:prompts}), whose argument is a free-text description of the region to inspect. A separate grounding model maps the description to a bounding box. The box is padded by 20\% per side, squared, cropped, and upscaled to a square whose side is the image's shorter side when the padded box is smaller than that. The crop is returned to the planner as an image, and the planner answers. The planner never sees the grounder's text output unless a condition says so.

\begin{figure}[t]
\centering
\begin{tikzpicture}[
  node distance=4mm and 6mm, font=\footnotesize,
  box/.style={draw, rounded corners=2pt, align=center, inner sep=3pt, minimum height=8mm},
  ev/.style={draw, fill=gray!8, align=left, inner sep=3pt, font=\scriptsize},
  >={Stealth[length=2mm]}]
\node[box] (q) {question\\+ image};
\node[box, right=of q] (p1) {planner\\(tool available)};
\node[box, right=of p1] (call) {tool call:\\``the red cup''};
\node[box, right=of call] (g) {grounder\\$\rightarrow$ box};
\draw[->] (q) -- (p1); \draw[->] (p1) -- (call); \draw[->] (call) -- (g);
\node[draw, dashed, rounded corners, fit=(q)(p1)(call), inner sep=4pt, label={[font=\scriptsize]above:frozen once per item}] {};
\node[box, below=10mm of p1] (hist) {frozen history:\\question + image,\\call (args \texttt{\{\}}), tool text};
\node[ev, right=8mm of hist] (evid) {returned evidence (one per condition):\\
selected crop $\cdot$ full image (duplicate) $\cdot$ shifted crop\\
black image $\cdot$ 2$\times$2 zoomed tiles $\cdot$ oracle crop\\
\emph{text only:} call text $\cdot$ grounder label $\cdot$ grounder box};
\node[box, below=6mm of hist] (ans) {planner answers};
\draw[->] (g.south) -- (g.south |- evid.north);
\draw[->] (hist) -- (ans); \draw[->] (evid.south) |- (ans);
\draw[->] (call.south) -- ++(0,-4mm) -| (hist.north);
\end{tikzpicture}
\caption{Frozen replay. Each item's localization turn is run once; the planner's tool call goes to the grounder. Every condition then replays the same pre-call history and differs only in what the tool returns. Image conditions add the evidence in a user turn after the tool turn; text-only conditions return text in the tool turn.}
\label{fig:schematic}
\end{figure}
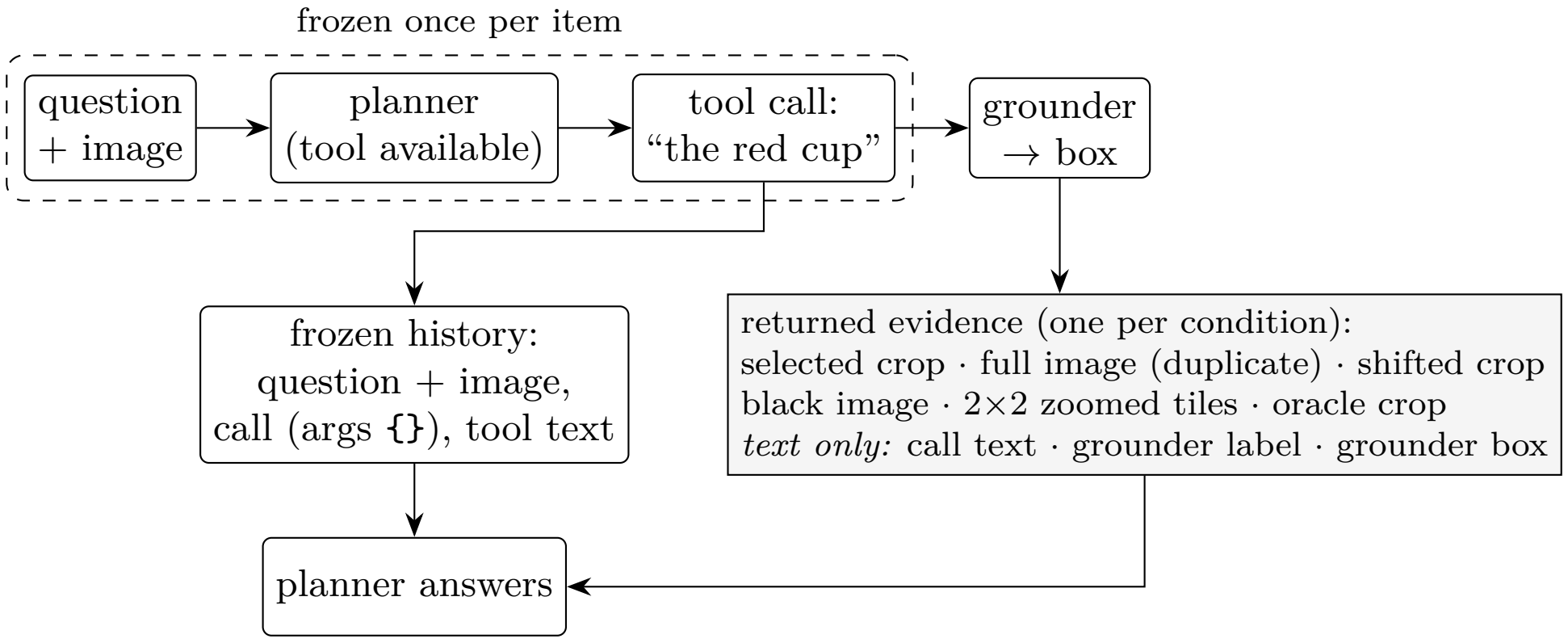

\paragraph{Freezing the history.}
For each item we run one localization turn: the planner is asked the question with the tool available, and its first tool call is passed to the grounder. If the planner answers without calling the tool, or the grounder returns no valid box, the item is a localization failure (scored below). The answer history is then built once and shared by every replay condition (Figure~\ref{fig:schematic}):
\begin{enumerate}[nosep]
  \item the user turn: question and base image;
  \item one assistant tool call, with arguments redacted to \texttt{\{\}} and no reasoning text kept;
  \item the tool turn, which carries only text: \texttt{ROI image returned.} for image conditions;
  \item for image conditions, a further user turn holding the returned image or images;
  \item one answer continuation from the planner.
\end{enumerate}
Image conditions differ only in item~4. The text-only conditions (\cond{scaffold\_only}, \cond{label\_only}, \cond{bbox\_only}) have no item~4 and change the tool text or the call arguments instead (Table~\ref{tab:conditions}). Their histories therefore differ structurally from the image conditions', and for one planner this difference is visible to the model: Qwen3.8's chat template drops the empty thinking block from the tool-call turn only when a later user turn follows, so the text-only conditions keep an empty \texttt{<think></think>} that the image conditions lack. We disclosed this in the preregistration, and contrasts between a text-only and an image condition should be read with it in mind. The freeze is at the tool call: no reasoning generated after an observation is replayed.

\paragraph{Evidence conditions.}
Table~\ref{tab:conditions} lists the returns. Study~1 used the first four and the direct reference; Study~2 added the rest. The first three controls each remove one thing the selected crop provides. The \emph{duplicate full image} tests whether ``another look'' explains the gain. It is letterboxed to the selected crop's exact dimensions, so it differs from the crop only in content. Because the crop's dimensions are usually the image's shorter side squared, the duplicate is delivered at a median 0.67 pixels per native pixel, below the base image already in the history (Table~\ref{tab:magnification}). The \emph{shifted crop} tests generic zoom. It has the selected box's size, an IoU of at most 0.10 with it, and the same padding and upscaling. When no such placement exists, the next item of the same benchmark and stratum donates its selected crop (15--25 of 1,181 items per run), and when the shifted crop's dimensions differ from the selected crop's it is letterboxed to them (52--76 items per run). The \emph{black image} tests whether any returned pixels matter. The \emph{oracle crop} is the ground-truth box (TreeBench: the union of boxes) through the same pipeline, letterboxed to the selected crop's dimensions when they differ (181--184 of 1,181 items per planner). The \emph{zoomed tiles} are the four quadrants of the image, each through the same pipeline. They magnify much less than a selected crop: a median 1.11 delivered pixels per native pixel, against about 3 for the selected crop on ZoomBench (Table~\ref{tab:magnification}).

\begin{table}[t]
\centering
\small
\caption{Evidence conditions. All share the frozen pre-call history; image conditions add a user turn with the evidence, text-only conditions do not. ``Crop dims'' means the selected crop's exact width and height.}
\label{tab:conditions}
\resizebox{\linewidth}{!}{%
\begin{tabular}{@{}llll@{}}
\toprule
Condition & Call args & Tool text & Evidence \\
\midrule
\cond{selected\_crop} & \texttt{\{\}} & \texttt{ROI image returned.} & grounder crop \\
\cond{full\_image} & \texttt{\{\}} & \texttt{ROI image returned.} & full image, letterboxed to crop dims \\
\cond{shifted\_crop} & \texttt{\{\}} & \texttt{ROI image returned.} & same-size crop, IoU $\le 0.10$ \\
\cond{black\_crop} & \texttt{\{\}} & \texttt{ROI image returned.} & black, crop dims \\
\midrule
\multicolumn{4}{@{}l}{\emph{Study 2 only}} \\
\cond{zoomed\_tiles} & \texttt{\{\}} & \texttt{ROI image returned.} & the four quadrants, each padded and upscaled ($\approx$1.1$\times$) \\
\cond{oracle\_crop} & \texttt{\{\}} & \texttt{ROI image returned.} & ground-truth box through the crop pipeline \\
\cond{scaffold\_only} & planner's query & \texttt{[Image output skipped]} & none \\
\cond{label\_only} & \texttt{\{\}} & \texttt{Detector label: <label>.} & none \\
\cond{bbox\_only} & \texttt{\{\}} & \texttt{Detector bbox: <x1,y1,x2,y2>.} & none \\
\midrule
\cond{direct\_one\_turn} & \multicolumn{3}{l}{question and image, no tools (reference)} \\
\cond{direct\_sc3} & \multicolumn{3}{l}{3 samples, majority vote (Study 2; equal-budget reference)} \\
\bottomrule
\end{tabular}}
\end{table}

\paragraph{Scoring.}
The parser reads a leading option letter, restricted to the item's options, or a leading integer for counting items. It does not map free-form option text to letters. A response with text from the model's reasoning channel in its answer, or a tool call emitted instead of an answer, is unparseable. Analysis is intention-to-treat: localization failures, unparseable answers and answers cut off at the token cap all count as incorrect. A localization failure makes every replay condition of that item incorrect, while its direct reference still runs.

\paragraph{Statistics.}
Each contrast is a paired item-level accuracy difference. We report a paired percentile-bootstrap 95\% interval (10,000 resamples) and an exact two-sided McNemar test, Holm-adjusted within each preregistered family. The decision thresholds were fixed in advance. A hypothesis is \emph{supported} by a difference of at least 5 points, with the interval's lower bound above 0 and adjusted $p<0.05$; \emph{equivalence} means within $\pm 3$ points, with the interval spanning 0; anything else is \emph{inconclusive}. Differences between strata are difference-in-differences with stratified bootstrap intervals.

\paragraph{Preregistration and locks.}
Before any held-out or main-phase call, each study wrote a lock: the item manifest with image hashes, the plan (hypotheses, conditions, seeds, condition orders, caps and prompt hashes), and the hash of both. The runner refuses to start unless the lock's digest matches, and refuses the main phase unless a smoke gate on fixed smoke rows has passed for the exact implementation. Earlier calls existed and are disclosed: a 30-item V$^*$ pilot whose items are excluded from Study~1, calibration calls that fixed the planners' settings, and the smoke rows, which are drawn from the evaluated sets. All hypotheses and primary analyses were fixed in the lock; analyses added later are labelled post hoc. The locks, preregistration documents, a curated copy of the decision log, code snapshots and raw records (without benchmark images) are released at \releaseurl{}. They carry no third-party timestamp: the evidence for their order is the lock digests, file hashes and the decision log, not an external registry. Deviations after locking are disclosed in Appendix~\ref{app:deviations}.

\section{Study 1: Do the returned pixels matter? (V$^*$)}
\label{sec:study1}

Study~1 asks the first question on one planner, one grounder and one benchmark: does the selected crop's content matter, or would any extra turn, look or zoom do as well?

\paragraph{Setup.}
The planner is Gemma-4-31B-it \citep{gemma4card}, a 5.0-bit-per-weight ExLlamaV3 quantization \citep{exllamav3} run locally with thinking on and greedy decoding. In this configuration every image is resized to about 0.65 megapixels (280 visual tokens). The grounder is Qwen2.5-VL-7B-Instruct \citep{bai2025qwen25vl}. The items are the 161 V$^*$ items \citep{wu2023vstar} that an earlier pilot had not used; the 30 pilot items, whose outcomes we had seen, are excluded. The strata were fixed in advance. The primary stratum is the 85 \texttt{direct\_attributes} items, and the 76 \texttt{relative\_position} items form a secondary stratum, where we expected no effect because a single crop usually cannot contain both objects of a spatial relation. Three competing explanations of the pilot's signal were registered with prior weights. H6a: the relevant pixels cause it. H6b: a nonspecific intervention causes it (an extra turn, a duplicate look, or generic zoom). H6c: the signal does not reproduce. Answers were capped at 4,096 tokens. The run used 977 of the 978 capped planner calls and about 2.8 GPU-hours.

\begin{figure}[t]
\centering
\includegraphics[width=\linewidth]{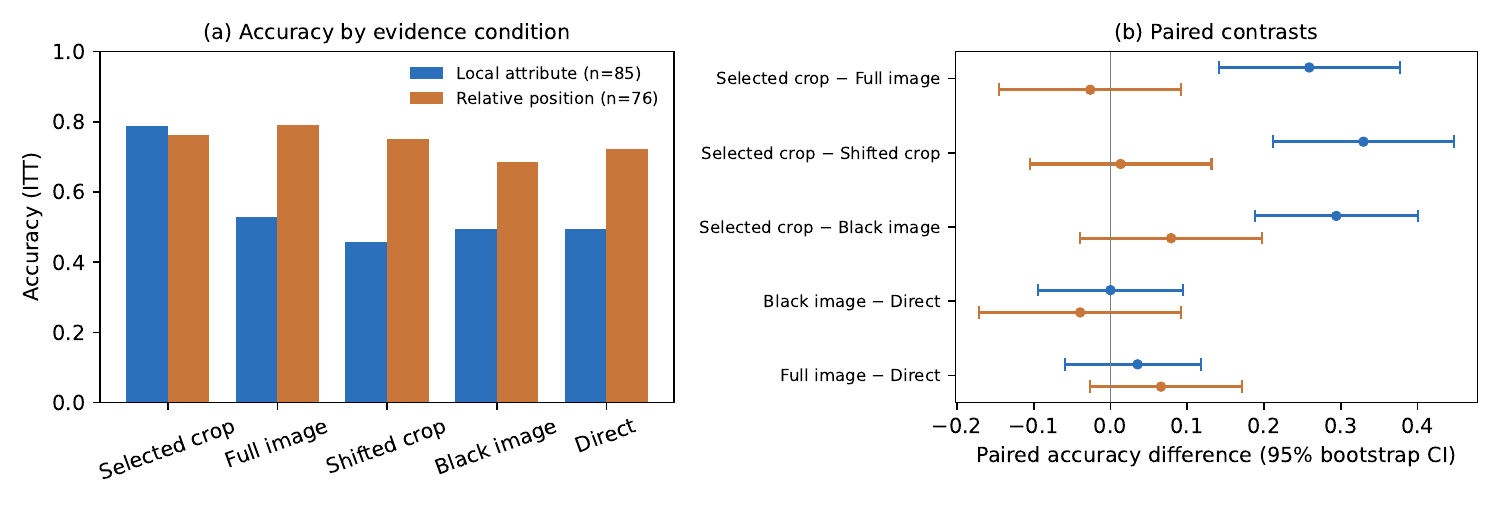}
\caption{Study 1. (a) Accuracy by returned evidence, under the identical frozen history. (b) Paired differences with 95\% bootstrap intervals; blue is the attribute stratum, orange the relative-position stratum. Generated by \texttt{paper/scripts/fig\_study1.py} from the locked run's \texttt{analysis.json}.}
\label{fig:study1}
\end{figure}

\paragraph{The selected crop's pixels cause the gain.}
Table~\ref{tab:study1} and Figure~\ref{fig:study1} give the results. In the primary stratum the selected crop reached 0.788, against 0.529 for the duplicate full image and 0.459 for the shifted crop. The crop beats the full image by $+0.259$ (95\% CI $[0.141, 0.376]$) and the shifted crop by $+0.329$ $[0.212, 0.447]$, both with Holm $p<10^{-3}$ (discordant pairs and exact $p$ values in Appendix~\ref{app:study1-details}). H6a is supported, and H6b and H6c are falsified.

The replay itself adds nothing. The full, shifted and black replays all land at the direct reference (full $-$ direct $+0.035$, shifted $-$ direct $-0.035$, black $-$ direct $0.000$, all non-significant), so the extra synthetic turn, a duplicate look and generic zoom add nothing. In the registered secondary family, the selected crop beats the black image by $+0.294$ $[0.188, 0.400]$, and the black image equals the direct reference ($0.000$ $[-0.094, 0.094]$). What matters is the content of the returned pixels; an empty return adds nothing.

As predicted, the relative-position stratum shows no effect: selected $-$ full is $-0.026$ and selected $-$ shifted $+0.013$. The difference-in-differences against the attribute stratum is $+0.285$ $[0.118, 0.457]$ and $+0.316$ $[0.149, 0.482]$.

\begin{table}[t]
\centering
\small
\caption{Study 1 accuracy (intention-to-treat) and parse rate by condition. Gemma-4-31B planner, Qwen2.5-VL-7B grounder, held-out V$^*$ items.}
\label{tab:study1}
\begin{tabular}{@{}lcccc@{}}
\toprule
& \multicolumn{2}{c}{Attribute ($n=85$)} & \multicolumn{2}{c}{Relative position ($n=76$)} \\
\cmidrule(lr){2-3}\cmidrule(l){4-5}
Condition & Acc. & Parsed & Acc. & Parsed \\
\midrule
Selected crop & \textbf{0.788} & 0.976 & 0.763 & 0.934 \\
Full image (duplicate) & 0.529 & 0.929 & 0.789 & 0.934 \\
Shifted crop & 0.459 & 0.765 & 0.750 & 0.908 \\
Black image & 0.494 & 0.835 & 0.684 & 0.816 \\
Direct (one turn) & 0.494 & 0.894 & 0.724 & 0.947 \\
\bottomrule
\end{tabular}
\end{table}

\paragraph{Gemma often asks again when the return is uninformative (post hoc, descriptive).}
Parse rates differ by condition (Table~\ref{tab:study1}). In the attribute stratum, most unparseable answers under the shifted and black returns are new tool calls: 14 each, against 0 for the selected crop and 3 for the full image. When the returned image is uninformative, Gemma often asks for another crop instead of answering, so the planner does look at what comes back. This contrasts with the ``calling without looking'' pattern that \citet{wang2026illusion} report most clearly for DeepEyes, and resembles their Mini-o3 and Qwen3-VL rollouts, which often respond to corrupted crops with further calls. The remaining unparseable answers are reasoning cut off at the 4,096-token cap, most often for the direct reference, which slightly penalizes it. Among parsed answers only, accuracies were 0.807 (selected), 0.570 (full), 0.600 (shifted), 0.592 (black) and 0.553 (direct), so the selected-crop effect does not depend on how unparseable answers are scored. This decomposition was not preregistered. The registered descriptives and execution disclosures are in Appendix~\ref{app:study1-details}.

\paragraph{What Study 1 does not show.}
Study~1 shows that the crop's pixels matter for one planner, one grounder and one near-saturated benchmark. It does not show that the result generalizes, and it does not include the controls that separate pixels from text. Those are Study~2's purpose. Study~1 also has no grounder-alone baseline: the grounder was never asked to answer, so Study~1 cannot say whether the planner adds anything over the grounder. Study~2 adds that condition.

Gemma sees every image at about 0.65 megapixels. The crop may therefore partly restore resolution that the planner threw away, rather than supply evidence it could not otherwise use. Study~2 tests this with a planner that sees images at native resolution (H13).

\section{Study 2: Pixels, scaffold or grounder, across planners and benchmarks}
\label{sec:study2}

A tool call brings four candidates for the gain with it: (a) the returned pixels, (b) the planner's own call-time text, (c) text leaked by the grounder, and (d) generic extra resolution or compute. Study~2 asks whether Study~1's answer generalizes and which of the four carries the gain. It also asks whether the answer depends on how many pixels the planner sees. Study~2 is a prospective replication: Study~1's result was known, and the extensions were registered before any Study~2 outcome. The preregistration was finalized on 2026-11-05 and locked before any main-phase call (Appendix~\ref{app:deviations}).

\subsection{Design}

\paragraph{Benchmarks.} ZoomBench \citep{wei2026zwz} is the primary benchmark. We use 844 of its 845 items, 620 multiple-choice and 224 integer counting; one item was excluded before any run because its gold label is not among its options. Every item has one ground-truth box, so oracle crops are well defined, and the median target covers 3.9\% of the image. TreeBench \citep{wang2025treebench} is secondary. We use 337 of its 405 items: the 68 OCR items render the question into the image and were excluded before any run. The rest are split, from metadata, into single-box and multi-box items. Both benchmarks receive the same letter-answer instruction for every planner and condition, so absolute numbers are not directly comparable to published leaderboards.

\paragraph{Planners.} The three planners span very different visual budgets. Gemma-4-31B \citep{gemma4card} runs as in Study~1, at 280 visual tokens, about 0.65 megapixels per image. This is the pinned snapshot's default and Study~1's setting, kept so that Study~2 replicates Study~1; Gemma supports up to 1,120 tokens, and Study~3 runs it there. Qwen3.8-27B \citep{qwen38card} runs locally with the same quantizer and bit width as Gemma, at native resolution up to 4.19 megapixels per image. GPT-6 Luna, OpenAI's low-cost API model, was called through the Responses API \citep{openaipricing} under the model ID \texttt{gpt-6-luna} between 7 and 11 November 2026; OpenAI lists no dated snapshot for it, so the exact version cannot be pinned. All three think before answering at medium reasoning effort, under the same 8,192-token answer cap across planners and conditions. The local planners decode greedily, and their self-consistency samples use temperature 0.7. Luna rejects a temperature parameter, so all its calls use the API's default sampling.

\paragraph{Grounders.} The primary grounder is Qwen2.5-VL-7B, as in Study~1. Qwen3-VL-8B \citep{bai2025qwen3vl} is a robustness replication. It re-grounds each planner's saved query, so the planner is not asked again, and only the four conditions whose evidence depends on the box are re-run. Each grounder also answers every item directly (\cond{grounder\_alone}).

\paragraph{Conditions and hypotheses.} All conditions in Table~\ref{tab:conditions} run on every item, for every planner, under the primary grounder. A seeded 25\% subset adds two more: \cond{scaffold\_plus\_crop}, the natural, unredacted history, and \cond{end\_to\_end\_single}, a natural single-crop run that measures how far frozen replay drifts from end-to-end behavior. Table~\ref{tab:hypotheses} lists the hypotheses. H7--H12 are decided per planner $\times$ benchmark $\times$ grounder, with Holm correction within each family. Conclusions come from the primary-grounder cells; the second grounder's cells are a robustness replication. H13 is a single cross-planner criterion. Each planner made about 22,000 calls; Appendix~\ref{app:study2-details} gives the scale, the caps and the execution record.

\begin{table}[t]
\centering
\small
\caption{Study 2 preregistered hypotheses. ``Beats'' means the support rule of \S\ref{sec:method}. Confidences are the preregistered working weights. Results are under the primary grounder; ZB is ZoomBench, TB TreeBench.}
\label{tab:hypotheses}
\begin{tabular}{@{}p{0.06\linewidth}p{0.5\linewidth}p{0.07\linewidth}p{0.27\linewidth}@{}}
\toprule
& Prediction & Conf. & Result \\
\midrule
H7 & Pixel causality generalizes: on ZoomBench, selected beats full, shifted and black, for each planner. & 0.60 & ZB: supported, all three. TB: inconclusive, all three \\
H8 & The planner's call text alone (\cond{scaffold\_only}) stays within $\pm 3$ of direct, and selected beats it. & 0.55 & ZB: supported (Gemma, Luna); inconclusive (Qwen3.8). TB: falsified (Gemma, Luna); inconclusive (Qwen3.8) \\
H9 & Grounder label text leaks: \cond{label\_only} beats direct where the label contains the gold answer, and not elsewhere. & 0.50 & Not supported in any cell; the label mostly echoes the planner's query (\S\ref{sec:study2-results}) \\
H10 & Choosing a region beats zooming everywhere: selected beats \cond{zoomed\_tiles}. & 0.55 & ZB: supported (Gemma, Qwen3.8); inconclusive (Luna). TB: falsified (Gemma, Qwen3.8); inconclusive (Luna). Tiles magnify far less than crops \\
H11 & Localization error binds: oracle beats selected, and the gap concentrates where the selected box misses (IoU $<0.1$). & 0.50 & Falsified on both benchmarks: oracle $\approx$ selected; a gap only where the box misses \\
H12 & The effect is local: on TreeBench, selected $-$ full is larger for single-box than for multi-box items. & -- & Not supported \\
H13 & The visual budget moderates the effect: the selected $-$ full gap is at least 5 points smaller for Qwen3.8 than for Gemma (paired DiD). & 0.60 & Falsified under the registered estimand ($-0.019$); unresolved, as that estimand rests on a confounded control (Table~\ref{tab:h13}) \\
\bottomrule
\end{tabular}
\end{table}

\subsection{Results}
\label{sec:study2-results}

\begin{figure}[t]
\centering
\includegraphics[width=\linewidth]{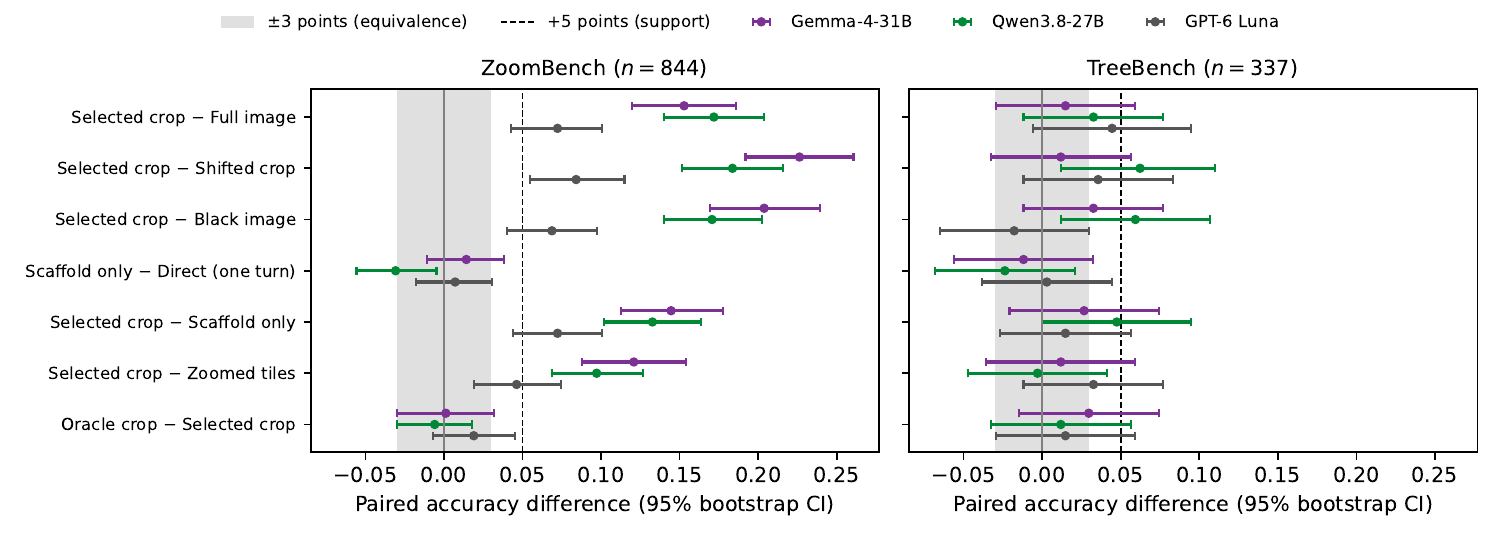}
\caption{Study 2 registered contrasts under the primary grounder (Qwen2.5-VL-7B), with paired 95\% bootstrap intervals. The grey band is the $\pm 3$-point equivalence region and the dashed line the 5-point support threshold. Generated by \texttt{paper/scripts/fig\_study2.py} from the locked run's \texttt{analysis.json}.}
\label{fig:study2}
\end{figure}

Table~\ref{tab:study2} gives accuracy by condition under the primary grounder, and Figure~\ref{fig:study2} the registered paired contrasts. A contrast is a paired accuracy difference with its 95\% bootstrap interval. Discordant pairs, Holm-adjusted exact McNemar $p$ values, the provenance of every number and the execution record (localization failures, outages, token-cap loops and re-requests) are in Appendix~\ref{app:study2-details}. Post-hoc analyses are labelled as such.

\begin{table}[t]
\centering
\small
\caption{Study 2 accuracy (intention-to-treat) by condition, primary grounder (Qwen2.5-VL-7B). \cond{grounder\_alone} is the grounder answering directly and is the same for every planner.}
\label{tab:study2}
\begin{tabular}{@{}lcccccc@{}}
\toprule
& \multicolumn{3}{c}{ZoomBench ($n=844$)} & \multicolumn{3}{c}{TreeBench ($n=337$)} \\
\cmidrule(lr){2-4}\cmidrule(l){5-7}
Condition & Gemma & Qwen3.8 & Luna & Gemma & Qwen3.8 & Luna \\
\midrule
Selected crop & 0.589 & 0.720 & 0.685 & 0.457 & 0.573 & 0.576 \\
Full image & 0.436 & 0.549 & 0.613 & 0.442 & 0.540 & 0.531 \\
Shifted crop & 0.363 & 0.537 & 0.601 & 0.445 & 0.510 & 0.540 \\
Black image & 0.385 & 0.550 & 0.616 & 0.424 & 0.513 & 0.593 \\
Zoomed tiles & 0.468 & 0.623 & 0.639 & 0.445 & 0.576 & 0.543 \\
Oracle crop & 0.590 & 0.714 & 0.704 & 0.487 & 0.585 & 0.591 \\
Scaffold only & 0.444 & 0.588 & 0.613 & 0.430 & 0.525 & 0.561 \\
Label only & 0.432 & 0.575 & 0.562 & 0.439 & 0.478 & 0.531 \\
Box only & 0.451 & 0.489 & 0.592 & 0.398 & 0.448 & 0.543 \\
Direct (one turn) & 0.430 & 0.618 & 0.605 & 0.442 & 0.549 & 0.558 \\
Direct, SC@3 & 0.457 & 0.630 & 0.609 & 0.448 & 0.588 & 0.549 \\
Grounder alone & 0.461 & 0.461 & 0.461 & 0.374 & 0.374 & 0.374 \\
\bottomrule
\end{tabular}
\end{table}

\begin{figure}[!tbp]
\centering
\includegraphics[width=\linewidth]{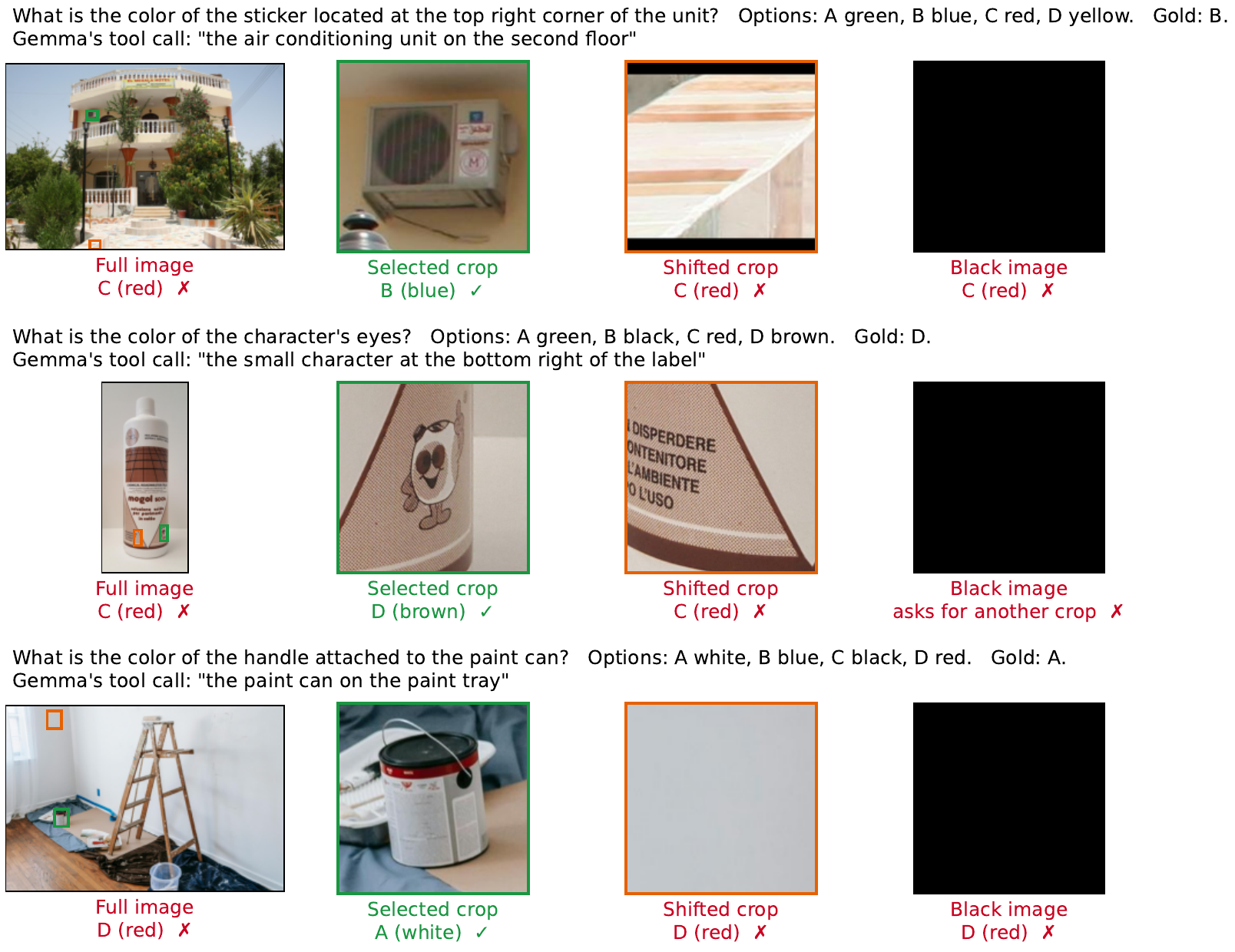}
\caption{Three ZoomBench items on which Gemma-4-31B's answer flips with the returned crop (Study~2, primary grounder Qwen2.5-VL-7B). Each row shows the full image with Gemma's selected box (green) and the matched shifted box (orange), then the three returned images, with Gemma's answer under each; a request for another crop is scored incorrect. The boxes are drawn for the reader only: the planner saw the unmarked image. The items were chosen to illustrate, not at random, from ZoomBench images that are not from SA-1B (shorter side not 1,500~pixels), among items where the selected crop is answered correctly and the full image, shifted crop and black image incorrectly by at least two planners, and with no identifiable people. Images: ZoomBench \citep{wei2026zwz}, whose authors list its non-SA-1B image sources as LAION-5B \citep{schuhmann2022laion}, Meta CLIP~2 \citep{chuang2025metaclip2}, Visual Genome \citep{krishna2016visualgenome}, CC12M \citep{changpinyo2021cc12m} and STPLS3D \citep{chen2022stpls3d}; ZoomBench does not record which of these each image comes from. Generated by \texttt{paper/scripts/fig\_examples.py} from the locked run's records.}
\label{fig:examples}
\end{figure}

\paragraph{On ZoomBench the crop's pixels carry the gain for every planner.} The selected crop beats the full image, the shifted crop and the black image for all three planners, under both grounders (H7, supported). Against the full image the gain is $+0.153$ $[0.120, 0.186]$ for Gemma, $+0.172$ $[0.140, 0.204]$ for Qwen3.8 and $+0.072$ $[0.043, 0.101]$ for Luna. Under Qwen3-VL-8B the same nine contrasts range from $+0.057$ to $+0.217$, all supported. Gemma and Qwen3.8 often ask for another crop instead of answering after an uninformative return, which is scored incorrect, so re-requests inflate the contrasts against uninformative returns. They do not create them. Over items where both conditions were answered (post hoc, Table~\ref{tab:complete-case}), Gemma's selected $-$ shifted falls from $+0.226$ to $+0.130$ $[0.095, 0.165]$, and every ZoomBench pixel contrast stays positive with its interval above zero. The effect holds for both multiple-choice and counting items (Table~\ref{tab:format}), and is larger for counting, most clearly for Luna ($+0.052$ multiple-choice, $+0.129$ counting). Figure~\ref{fig:examples} shows three items where Gemma's answer flips with the returned crop; they were chosen to illustrate, not sampled.

On TreeBench the effect is small and not established. Selected $-$ full is $+0.015$ (Gemma), $+0.033$ (Qwen3.8) and $+0.045$ (Luna) under the primary grounder, none significant (H7, inconclusive there). Under Qwen3-VL-8B, Gemma's three TreeBench contrasts are supported (selected $-$ full $+0.050$ $[0.006, 0.095]$, Holm $p=0.036$). Luna answers TreeBench slightly \emph{better} after a black image than after the selected crop ($-0.018$ and $-0.036$, not significant).

\paragraph{The planner's call text alone does not help.} Replayed without the crop, the planner's query string adds nothing over answering directly for Gemma ($+0.014$ $[-0.011, 0.038]$) or Luna ($+0.007$), and the selected crop beats it by $+0.145$ and $+0.072$ (H8, supported for both on ZoomBench). For Qwen3.8 the scaffold is slightly \emph{harmful}, $-0.031$ $[-0.056, -0.005]$ (Holm $p=0.023$). That is just outside the $\pm 3$-point band, so the prediction is inconclusive for Qwen3.8 (H8) even though selected beats scaffold by $+0.133$. Qwen3.8 is also the planner whose text-only histories carry the extra empty thinking block (\S\ref{sec:method}), so this small deficit may be structural. On TreeBench, where the crop itself adds little, selected and scaffold are within 3 points for Gemma and Luna under the primary grounder, which the registered rule scores as falsified.

Our scaffold is the planner's query string, with no reasoning; TextCall's scaffold is reasoning text plus crop code \citep{shao2026textcall}. For Luna the difference is moot, because it emits essentially no reasoning before its call (median 44 output tokens per localization turn, including the call; Study~2b). For the local planners, Study~2b tests it.

\paragraph{The grounder's label mostly echoes the planner's query.} We meant to test whether the grounder's label leaks the answer (H9). The test cannot work as intended, because the label mostly repeats the planner's own query (post hoc). The label equals the query on 91\% of Gemma's localizations and 79\% of Qwen3.8's under Qwen2.5-VL, and on 100\% and 97\% under Qwen3-VL-8B; for Luna it is a substring of the query on 81--84\%. The label-only return is therefore a second scaffold condition, and the registered ``leakage stratum'' is really the 0.6--3.0\% of items where the planner's query names the gold answer. No cell supports the leakage prediction. Outside that stratum, label-only $-$ direct on ZoomBench is $-0.043$ $[-0.070, -0.016]$ for Qwen3.8, $-0.044$ $[-0.071, -0.019]$ for Luna and $0.000$ for Gemma.

The one true text channel from the grounder is the box coordinates (\cond{bbox\_only}). They stay within 0.023 of direct for Gemma and Luna. They cost Qwen3.8 $-0.129$ $[-0.159, -0.100]$, largely because Qwen3.8 then asks for another crop (136 re-requests).

\paragraph{A grounded crop beats a 2$\times$2 tiling, but the tiles magnify far less.} On ZoomBench the selected crop beats the zoomed tiles by $+0.121$ $[0.088, 0.154]$ for Gemma and $+0.097$ $[0.069, 0.127]$ for Qwen3.8 (H10, supported). For Luna the margin is $+0.046$ $[0.019, 0.075]$, significant but below the 5-point threshold (inconclusive). On TreeBench, under the primary grounder, the difference is at most $+0.033$. The tiles deliver a median 1.11 pixels per native pixel, against about 3 for the selected crop (Table~\ref{tab:magnification}), and for planners that already see the image at native resolution they add no new pixels at all. So one grounded region beats four nearly unmagnified quadrants. That does not show that choosing beats zooming at equal magnification.

\paragraph{The oracle crop adds nothing on average, and helps only where the box misses.} On ZoomBench, oracle $-$ selected is $+0.001$ $[-0.030, 0.032]$ for Gemma, $-0.006$ for Qwen3.8 and $+0.019$ for Luna (H11, falsified under the primary grounder on both benchmarks). Under Qwen3-VL-8B, Luna's ZoomBench oracle gap is $+0.031$ $[0.005, 0.057]$ (inconclusive). The selected box overlaps the ground truth with median IoU 0.57--0.69 on ZoomBench, but 23--29\% of items have IoU below 0.1. On those items, oracle $-$ selected is $+0.077$ (Gemma), $+0.021$ (Qwen3.8) and $+0.074$ (Luna); on items the box hits, it is $-0.030$ to $-0.003$. The registered difference-in-differences is $+0.108$ $[0.031, 0.182]$ for Gemma and $+0.078$ $[0.012, 0.144]$ for Luna, and $+0.035$ $[-0.038, 0.108]$ for Qwen3.8. Misses are common, yet the oracle recovers only 2--8 points on them, and on hits the selected crop is as good as the oracle, so the average gap is small.

\paragraph{On TreeBench the effect is no larger for single-box items.} Selected $-$ full is not larger for single-box than for multi-box items in any cell (H12, not supported; Appendix~\ref{app:study2-details}).

\paragraph{The budget question: falsified as registered, but unresolved.} The registered estimand (H13) is Gemma's selected $-$ full minus Qwen3.8's on ZoomBench, a paired DiD. It is $-0.019$ $[-0.063, 0.025]$: within $\pm 3$ points with the interval spanning zero, which the registered rule scores as falsified. That rule is not an equivalence test, and the interval allows a 6-point difference either way. The estimand also leans on one control, Qwen3.8's full-image replay, and that control is depressed in two ways. Qwen3.8 re-requests a crop after the full image on 75 ZoomBench items, so its full-image accuracy (0.549) falls below its own direct answer (0.618). And the duplicate full image is delivered at about 0.67 pixels per native pixel (Table~\ref{tab:magnification}), so for a planner that otherwise sees native resolution it is a downscaled look.

Under other controls (post hoc, Table~\ref{tab:h13}), the DiD favors Gemma but is established only against the direct answer, where it is $+0.057$ $[0.013, 0.101]$ for selected and $+0.064$ $[0.021, 0.107]$ for oracle, both meeting H13's support rule. Against black or shifted crops, without the re-requested items, or with re-requested full-image answers replaced by each planner's direct answer, it is $+0.023$ to $+0.043$, with intervals including zero. On the 738 items that Qwen3.8 sees at native resolution the pattern is the same ($-0.028$ against the full image, $+0.041$ against direct). Our conclusion is that the budget question is unresolved by this design. The registered contrast says no moderation, every control other than the full image gives a positive DiD of 2--6 points, and none of these is decisive. Luna, with the largest budget, gains least ($+0.072$), but Luna differs from the other two in more than its budget. Prior work points toward moderation \citep{zhang2026sinks,hu2026answerknows}, but not uniformly: in LFPC's trained agents at a 16k-token budget the ground-truth crop beats noise on V$^*$ by 2 points for DeepEyes and 7 for CoF-sft, and at 1k tokens the gap widens for CoF-sft and not for DeepEyes \citep{zhao2026lfpc}. Study~3 varies the budget within Gemma, from 280 to 1,120 tokens, and the gap does not shrink (H18a, \S\ref{sec:study3-results}).

\begin{table}[t]
\centering
\small
\caption{H13 sensitivity (post hoc). Gemma $-$ Qwen3.8 difference-in-differences on ZoomBench under the primary grounder, in points, with paired bootstrap 95\% intervals. Positive values mean Gemma gains more from the crop. Only the registered row was preregistered; its estimate and interval are those of the locked analysis (analysis.json), the other rows come from the post-hoc supplement.}
\label{tab:h13}
\begin{tabular}{@{}lcc@{}}
\toprule
Contrast & DiD [95\% CI] & Items \\
\midrule
Registered: selected $-$ full & -1.9 [-6.3, +2.5] & 844 \\
Oracle $-$ full & -1.2 [-5.6, +3.2] & 844 \\
Selected $-$ direct & +5.7 [+1.3, +10.1] & 844 \\
Oracle $-$ direct & +6.4 [+2.1, +10.7] & 844 \\
Selected $-$ black & +3.3 [-1.1, +7.6] & 844 \\
Selected $-$ shifted & +4.3 [-0.1, +8.5] & 844 \\
Selected $-$ full, items with no re-request & +3.3 [-1.1, +7.7] & 752 \\
Selected $-$ full, re-requested full answers replaced by direct & +2.3 [-2.0, +6.5] & 844 \\
Selected $-$ full, items Qwen3.8 sees at native resolution & -2.8 [-7.5, +1.8] & 738 \\
Selected $-$ direct, items Qwen3.8 sees at native resolution & +4.1 [-0.7, +8.7] & 738 \\
\bottomrule
\end{tabular}
\end{table}

\begin{table}[t]
\centering
\small
\caption{Intention-to-treat vs complete-case contrasts on ZoomBench (primary grounder), in points. Complete-case keeps items where both conditions produced a parseable answer (no re-request, no cut-off); the item count is in parentheses. Post hoc.}
\label{tab:complete-case}
\resizebox{\linewidth}{!}{%
\begin{tabular}{@{}lcccccc@{}}
\toprule
& \multicolumn{2}{c}{Gemma} & \multicolumn{2}{c}{Qwen3.8} & \multicolumn{2}{c}{Luna} \\ \cmidrule(lr){2-3}\cmidrule(lr){4-5}\cmidrule(l){6-7} Contrast & ITT & Complete case & ITT & Complete case & ITT & Complete case \\
\midrule
Selected crop $-$ Full image & +15.3 & +14.8 [+11.5, +18.2] (785) & +17.2 & +11.7 [+8.6, +14.9] (760) & +7.2 & +7.1 [+4.2, +10.1] (843) \\
Selected crop $-$ Shifted crop & +22.6 & +13.0 [+9.5, +16.5] (661) & +18.4 & +11.9 [+8.7, +15.1] (750) & +8.4 & +8.4 [+5.5, +11.4] (844) \\
Selected crop $-$ Black image & +20.4 & +12.7 [+9.2, +16.3] (686) & +17.1 & +13.4 [+10.3, +16.6] (767) & +6.9 & +6.9 [+4.0, +9.7] (844) \\
Selected crop $-$ Zoomed tiles & +12.1 & +12.2 [+9.0, +15.6] (793) & +9.7 & +8.3 [+5.5, +11.3] (807) & +4.6 & +4.6 [+1.8, +7.5] (844) \\
Scaffold only $-$ Direct (one turn) & +1.4 & +1.8 [-0.8, +4.2] (791) & -3.1 & -1.9 [-4.4, +0.5] (834) & +0.7 & +0.7 [-1.8, +3.1] (844) \\
Oracle crop $-$ Selected crop & +0.1 & +0.0 [-3.0, +3.0] (798) & -0.6 & -0.4 [-2.7, +1.9] (827) & +1.9 & +1.9 [-0.7, +4.5] (844) \\
\bottomrule
\end{tabular}
}
\end{table}

\begin{table}[t]
\centering
\small
\caption{ZoomBench contrasts by answer format (primary grounder; 620 multiple-choice and 224 counting items), in points with paired bootstrap 95\% intervals. A registered descriptive split.}
\label{tab:format}
\resizebox{\linewidth}{!}{%
\begin{tabular}{@{}lcccccc@{}}
\toprule
& \multicolumn{2}{c}{Gemma} & \multicolumn{2}{c}{Qwen3.8} & \multicolumn{2}{c}{Luna} \\ \cmidrule(lr){2-3}\cmidrule(lr){4-5}\cmidrule(l){6-7} Contrast & MC & Counting & MC & Counting & MC & Counting \\
\midrule
Selected $-$ full & +15.0 [+11.3, +18.9] & +16.1 [+8.9, +23.2] & +15.5 [+11.8, +19.2] & +21.9 [+15.6, +28.1] & +5.2 [+1.9, +8.4] & +12.9 [+7.1, +18.8] \\
Selected $-$ direct & +15.0 [+11.3, +18.9] & +18.3 [+11.2, +25.4] & +9.8 [+6.1, +13.5] & +11.2 [+4.9, +17.0] & +5.3 [+1.8, +8.9] & +15.2 [+8.9, +21.0] \\
Oracle $-$ full & +16.6 [+12.9, +20.3] & +12.1 [+4.9, +19.6] & +15.2 [+11.5, +18.9] & +20.5 [+14.3, +27.2] & +7.9 [+4.7, +11.1] & +12.5 [+6.2, +19.2] \\
Selected $-$ tiles & +11.1 [+7.3, +14.8] & +14.7 [+7.6, +21.9] & +10.5 [+7.3, +13.9] & +7.6 [+1.3, +13.8] & +1.0 [-2.3, +4.2] & +14.7 [+8.9, +20.5] \\
\bottomrule
\end{tabular}
}
\end{table}

\begin{table}[t]
\centering
\small
\caption{Delivered pixels per native pixel of each returned region (median and interquartile range), Gemma's histories; the other planners' medians differ by under 0.3. Each image is then resized by the planner's own encoder budget. Post hoc.}
\label{tab:magnification}
\begin{tabular}{@{}lcc@{}}
\toprule
Evidence & ZoomBench & TreeBench \\
\midrule
Full image & 0.67 (0.67--0.75) & 0.67 (0.67--0.67) \\
Selected crop & 3.14 (1.72--7.57) & 2.57 (1.45--4.86) \\
Oracle crop & 2.28 (1.45--3.96) & 1.85 (1.09--4.37) \\
Zoomed tiles & 1.11 (1.11--1.12) & 1.11 (1.11--1.11) \\
\bottomrule
\end{tabular}
\end{table}

\paragraph{Frozen replay shows no detectable drift from end-to-end behavior, and the pipeline beats its own grounder.} Two registered descriptive checks bear on how to read these results; the rest are in Appendix~\ref{app:study2-details}. On the 211-item ZoomBench subset, a natural end-to-end single-crop run differs from the frozen selected crop by $-0.014$ (Gemma), $+0.005$ (Qwen3.8) and $-0.028$ (Luna), none significant, though the intervals allow drift of up to about 8 points. And on ZoomBench the selected crop beats the grounder answering alone (0.461) for every planner. Gemma's direct answer (0.430) is below the grounder's own, so for Gemma at 280 tokens part of the pipeline's value may be giving a weak reader a better view.

\subsection{Study 2b: reasoning-bearing scaffold and a non-Qwen grounder (added after Study 2's results)}
\label{sec:study2b}

An independent pre-arXiv review raised two objections that Study~2 cannot answer, and we added two controls to pre-empt them. Both were preregistered and locked before any Study~2b call (Appendix~\ref{app:deviations}), but after Study~2's results were known, so they test pre-emption questions rather than blind predictions. Execution details are in Appendix~\ref{app:study2-details}.

\paragraph{Replaying the planner's pre-call reasoning adds no accuracy.} Study~2's scaffold strips all reasoning. We first planned this test with Luna, using its encrypted reasoning, but Luna does not reason before its call, so its query-only scaffold already contains everything it produced before the call. The test was amended, before any main-phase call, to Qwen3.8, whose thinking before the call is visible (median 115 completion tokens including the call). Qwen3.8 re-runs its localization on all 844 ZoomBench items, and its thinking is replayed verbatim as visible assistant text before the call. That is the TextCall-style scaffold. We predicted that this reasoning scaffold stays within $\pm 3$ of direct (H22) and that the oracle crop still beats it by at least 5 points (H23).

Both predictions held. The reasoning scaffold scored $-1.9$ points [$-4.5$, 0.7] against direct, within the equivalence margin as registered (H22, prediction confirmed), though its interval reaches below $-3$. With the reasoning in context, the oracle crop still beats the scaffold by 12.8 points [10.1, 15.5] (H23, supported). Adding the reasoning to the query string changed nothing ($-0.6$ [$-2.8$, 1.7] against \cond{scaffold\_only}), and the reasoning adds nothing to the oracle crop either (+0.4 [$-2.0$, 2.7]). For this planner, then, replaying its pre-call reasoning adds no accuracy, and the gain comes from the returned pixels.

The test is narrow. It covers one planner, whose reasoning before the call is short. The reasoning is replayed as visible assistant text, which is off-distribution for a model that normally thinks inside a hidden block. H23 uses the oracle crop, not the grounder's. As in Study~2, the text-only conditions keep an empty think block that the image conditions do not (\S\ref{sec:method}). And TextCall's comparison \citep{shao2026textcall} used a text-only judge on scaffolds from DeepEyes~V2 training trajectories, so the two results are not like for like. Within these limits, the reasoning-bearing scaffold does not substitute for the image here.

\paragraph{A non-Qwen grounder keeps the ZoomBench gain but shrinks it.} Both of Study~2's grounders are Qwen models, and so is one planner. Florence-2-large \citep{xiao2023florence2}, a non-Qwen phrase-grounding model, re-grounds Luna's saved Study~2 queries on all 1,181 items, and only the four box-dependent conditions are re-run, as in the Qwen3-VL pass. We predicted that the ZoomBench pixel result replicates (H24).

On ZoomBench the Florence-2 crop beats the full image by 3.9 points [1.1, 6.9], the shifted crop by 5.2 [2.4, 8.2] and the black image by 3.6 [0.6, 6.5]. All three intervals exclude zero and survive Holm correction, but two estimates fall short of the 5-point threshold, so the prediction is not met and is inconclusive as registered (H24). The direction matches Study~2, but the gain is smaller than with Qwen2.5-VL (7.2, 8.4 and 6.9 points). Luna answers 3.3 points [0.7, 5.9] worse from Florence-2's crop than from Qwen2.5-VL's, despite similar overlap with the target (median IoU 0.54 vs 0.59). Florence-2's boxes are larger, so its crops magnify less: a median of 2.1$\times$ delivered pixels per native pixel on ZoomBench, against 3.0$\times$ for Qwen2.5-VL (post hoc). Its label, like Qwen2.5-VL's, adds no answer of its own (post hoc; Appendix~\ref{app:study2-details}).

On TreeBench the prediction is falsified. Half of Florence-2's TreeBench boxes miss the target, and its crop scores below the shifted crop ($-6.5$ [$-11.3$, $-1.8$]) and the black image ($-8.6$ [$-13.1$, $-4.2$]): a wrong crop costs Luna more than an empty one.

So the crop's gain on ZoomBench does not depend on the grounder being a Qwen model, but its size does depend on the grounder, and a grounder that often misses can turn the crop into a liability.

\section{Study 3: Why do the crop's pixels help?}
\label{sec:study3}

Studies~1 and~2 show that the selected crop's pixels carry the gain. Study~3 asks why. The preregistration names four explanations, which are not exclusive:
\begin{enumerate}[nosep,label=E\arabic*]
  \item \textbf{Information.} The detail is not encoded in the full image at the planner's visual budget.
  \item \textbf{Clutter.} The detail is encoded, but surrounding content competes with it.
  \item \textbf{Attention.} The detail is encoded and survives the context, but answer generation does not attend to it.
  \item \textbf{Pointer.} The crop tells the planner which object the question means.
\end{enumerate}
Our working claim was that the answer depends on the budget: information loss for low-budget planners, and clutter, attention or pointing for high-budget ones. Part~A tests this in the black box, on all three Study~2 planners and with Gemma at two budgets. Part~B measures and intervenes inside one open model.

Study~3 was preregistered on 2026-11-08 and frozen on 2026-11-11. Part~A was locked, and its analysis code written, before Study~2's \texttt{analyze} ran, so no Study~2 accuracy was known when its design was fixed. Part~A started before Study~2 was terminal, a disclosed deviation: the original gate existed for GPU contention, not blindness. Part~B's implementation amendments were fixed after Study~2's results were known, but before any Part~B forward pass and before any Part~A accuracy was computed. Appendix~\ref{app:study3-details} lists every deviation.

\subsection{Design}

\paragraph{Evidence from the ground-truth box.}
Each condition replays the planner's own frozen Study~2 localization turn (question, base image and tool call), and only the returned image changes. Every image is built from the item's ground-truth box, padded as \texttt{crop\_roi} pads it (20\% expansion, squared); building on the planner's own box would mix localization error into every contrast. Study~2's oracle crop is the full-gain anchor and its full image the no-gain anchor. Both are reused for the arms Study~2 already ran and re-run for the new one. Everything else is Study~2's protocol: prompts, tool text, greedy decoding, the 8,192-token cap, the parser and intention-to-treat. The benchmark is ZoomBench (844 items). TreeBench was excluded because its multi-box targets make masking and pointing ambiguous.

\paragraph{Conditions.}
Six new conditions vary one factor at a time:
\begin{itemize}[nosep]
  \item \cond{boxed\_full}: the full image with the padded box outlined in red (an explicit pointer, clutter kept).
  \item \cond{masked\_full}: the full image with every pixel outside the padded box set to mid-grey (pointer, clutter removed, full-image resolution). \cond{masked\_full\_blur} blurs the outside instead, keeping its gist.
  \item \cond{crop\_lowres}: the oracle crop, downsampled by a factor $f$ and upsampled back, where $f$ equalizes the target's pixel information with Gemma@280's encoding of the full image. The target fills the frame, as in the oracle crop, but carries only the full image's detail. The same image goes to every arm, so for the other arms it is ``Gemma@280's information, without clutter''. The median $f$ is 0.30, and $f=1$ on 38 items.
  \item \cond{distractor\_set}: four crop-resolution images, the oracle crop and three same-size regions of the same image, in a seeded order (no pointer). \cond{distractor\_set\_boxed} frames the target image in red. The distractors are random regions, not matched objects.
\end{itemize}

\paragraph{Arms.}
There are four: Gemma-4-31B at its default 280 visual tokens (Gemma@280, primary), the same model at 1,120 tokens (Gemma@1120, a within-model budget manipulation), Qwen3.8-27B and Luna. Gemma@1120 reuses Gemma@280's frozen turn, re-encodes its base image at the higher budget and runs all nine conditions. The other arms run the six new ones and take their anchors from Study~2. Contrasts are paired within an arm. Qwen3.8 and Luna differ from Gemma in more than budget, so cross-planner contrasts are replications that carry that confound.

\paragraph{The decomposition.}
Table~\ref{tab:study3-hypotheses} lists the hypotheses, decided with the rules of \S\ref{sec:method} and Holm-corrected within each arm. Four contrasts form a sequential decomposition of the gap, in an order fixed in advance (ordering A):
\[
\underbrace{\text{full}\to\text{boxed}}_{\text{pointer, H16}}\to
\underbrace{\to\text{masked}}_{\text{clutter, H15}}\to
\underbrace{\to\text{lowres}}_{\text{compaction, H17}}\to
\underbrace{\to\text{oracle}}_{\text{information, H14}} .
\]
The shares telescope to the oracle crop minus the full image. When factors interact, a share depends on the order in which it is added, so a second ordering B adds resolution first, using the crop-resolution conditions: full $\to$ \cond{distractor\_set} (resolution and compaction) $\to$ \cond{distractor\_set\_boxed} (pointer) $\to$ oracle (clutter). The two orderings \emph{agree} on a share when it has the same sign under both and the paired interval of the difference includes 0. Ordering A's share is the registered estimate in either case. Ordering B's clutter is cross-image competition, not within-image surround, so a disagreement can reflect that difference as well as interaction.

\begin{table}[t]
\centering
\small
\caption{Study 3 preregistered hypotheses and results. Confidences are the preregistered working weights; H17 was registered as two-sided, without a prediction, and H21 as descriptive.}
\label{tab:study3-hypotheses}
\begin{tabular}{@{}p{0.07\linewidth}p{0.47\linewidth}p{0.07\linewidth}p{0.29\linewidth}@{}}
\toprule
& Prediction & Conf. & Result \\
\midrule
H14 & Information: \cond{oracle\_crop} beats \cond{crop\_lowres} at Gemma@280, and less at Gemma@1120. & 0.65 & Not supported. Reversed at Gemma@280 ($-0.026$, inconclusive); equivalent in the other three arms \\
H15 & Clutter: \cond{masked\_full} beats \cond{boxed\_full}. & 0.45 & Equivalent (Gemma@280, Gemma@1120, Luna); inconclusive (Qwen3.8) \\
H16 & Pointer: \cond{boxed\_full} beats \cond{full\_image}. & 0.35 & Supported for Qwen3.8 only; order-dependent there \\
H17 & Compaction: \cond{crop\_lowres} $-$ \cond{masked\_full}, two-sided. & -- & Positive and supported in all four arms \\
H18a & The gap shrinks from Gemma@280 to Gemma@1120. & 0.60 & Falsified \\
H18b & The clutter and pointer contrasts do not shrink with budget. & 0.40 & Supported \\
H18c & Information dominates at 280; clutter or pointer at 1,120. & -- & Falsified: information is the smaller at both budgets \\
H19 & White box: isolating the target's tokens in the LLM recovers $\ge 50\%$ of the gap. & 0.35 / 0.55 & Inconclusive at both budgets: isolation recovers nothing \\
H20 & White box: steering attention to the target beats steering to a shifted region by $\ge 5$. & 0.35 & Falsified (low budget); supported at the high budget, carried by the control \\
H21 & White box: where interference acts (encoder vs.\ LLM). & -- & Encoder, at both budgets; LLM isolation does nothing \\
\bottomrule
\end{tabular}
\end{table}

Part~A made 22,788 planner calls; Appendix~\ref{app:study3-details} gives the compute for each arm and the execution record.

\subsection{Part A results}
\label{sec:study3-results}
All Part~A numbers come from \nolinkurl{output/mechanism_run_20261111/analysis.json}, written by the locked analysis command on 2026-11-13 after all four arms were terminal. Table~\ref{tab:study3-accuracy} gives accuracy by condition, Table~\ref{tab:study3-contrasts} the registered contrasts, and Figure~\ref{fig:study3} the decomposition. Failed histories, outages, loops and re-requests are reported in Appendix~\ref{app:study3-details}.

\begin{table}[t]
\centering
\small
\caption{Study 3 Part A accuracy on ZoomBench (844 items) by arm and condition, intention-to-treat. \cond{full\_image}, \cond{oracle\_crop} and \cond{direct\_one\_turn} are Study~2's records for Gemma@280, Qwen3.8 and Luna, and new runs for Gemma@1120. Generated by \texttt{paper/scripts/study3\_tables.py} from the locked run's \texttt{analysis.json}.}
\label{tab:study3-accuracy}
\begin{tabular}{@{}lrrrr@{}}
\toprule
Condition & Gemma@280 & Gemma@1120 & Qwen3.8 & Luna \\
\midrule
\cond{full\_image} & 0.436 & 0.473 & 0.549 & 0.613 \\
\cond{boxed\_full} & 0.445 & 0.506 & 0.600 & 0.620 \\
\cond{masked\_full} & 0.462 & 0.517 & 0.628 & 0.618 \\
\cond{masked\_full\_blur} & 0.443 & 0.511 & 0.609 & 0.634 \\
\cond{crop\_lowres} & 0.616 & 0.646 & 0.698 & 0.698 \\
\cond{oracle\_crop} & 0.590 & 0.641 & 0.714 & 0.704 \\
\cond{distractor\_set} & 0.566 & 0.626 & 0.732 & 0.700 \\
\cond{distractor\_set\_boxed} & 0.594 & 0.633 & 0.723 & 0.709 \\
\cond{direct\_one\_turn} & 0.430 & 0.476 & 0.618 & 0.605 \\
\bottomrule
\end{tabular}
\end{table}

\begin{table*}[t]
\centering
\footnotesize
\caption{Study 3 Part A registered contrasts: paired difference in accuracy, 95\% bootstrap interval and decision (S supported, E equivalent, I inconclusive; Holm within each arm). Gap: \cond{oracle\_crop} $-$ \cond{full\_image}. Ordering A, which telescopes to the gap: H16 \cond{boxed\_full} $-$ \cond{full\_image}; H15 \cond{masked\_full} $-$ \cond{boxed\_full}; H17 \cond{crop\_lowres} $-$ \cond{masked\_full}; H14 \cond{oracle\_crop} $-$ \cond{crop\_lowres}. Crop-resolution companions used by ordering B: H16c \cond{distractor\_set\_boxed} $-$ \cond{distractor\_set}; H15c \cond{oracle\_crop} $-$ \cond{distractor\_set\_boxed}.}
\label{tab:study3-contrasts}
\begin{tabular}{@{}lllll@{}}
\toprule
Contrast & Gemma@280 & Gemma@1120 & Qwen3.8 & Luna \\
\midrule
Gap & \begin{tabular}[t]{@{}l@{}}$+0.154$\\{\scriptsize[0.121, 0.188]}\end{tabular} & \begin{tabular}[t]{@{}l@{}}$+0.168$\\{\scriptsize[0.136, 0.200]}\end{tabular} & \begin{tabular}[t]{@{}l@{}}$+0.166$\\{\scriptsize[0.134, 0.198]}\end{tabular} & \begin{tabular}[t]{@{}l@{}}$+0.091$\\{\scriptsize[0.062, 0.121]}\end{tabular} \\
H16 pointer & \begin{tabular}[t]{@{}l@{}}$+0.009$ E\\{\scriptsize[-0.014, 0.033]}\end{tabular} & \begin{tabular}[t]{@{}l@{}}$+0.033$ I\\{\scriptsize[0.011, 0.057]}\end{tabular} & \begin{tabular}[t]{@{}l@{}}$+0.051$ S\\{\scriptsize[0.028, 0.073]}\end{tabular} & \begin{tabular}[t]{@{}l@{}}$+0.007$ E\\{\scriptsize[-0.017, 0.031]}\end{tabular} \\
H15 clutter & \begin{tabular}[t]{@{}l@{}}$+0.017$ E\\{\scriptsize[-0.007, 0.040]}\end{tabular} & \begin{tabular}[t]{@{}l@{}}$+0.011$ E\\{\scriptsize[-0.015, 0.037]}\end{tabular} & \begin{tabular}[t]{@{}l@{}}$+0.028$ I\\{\scriptsize[0.007, 0.050]}\end{tabular} & \begin{tabular}[t]{@{}l@{}}$-0.001$ E\\{\scriptsize[-0.026, 0.024]}\end{tabular} \\
H17 compaction & \begin{tabular}[t]{@{}l@{}}$+0.154$ S\\{\scriptsize[0.121, 0.187]}\end{tabular} & \begin{tabular}[t]{@{}l@{}}$+0.129$ S\\{\scriptsize[0.098, 0.160]}\end{tabular} & \begin{tabular}[t]{@{}l@{}}$+0.070$ S\\{\scriptsize[0.041, 0.098]}\end{tabular} & \begin{tabular}[t]{@{}l@{}}$+0.079$ S\\{\scriptsize[0.051, 0.108]}\end{tabular} \\
H14 information & \begin{tabular}[t]{@{}l@{}}$-0.026$ I\\{\scriptsize[-0.051, -0.002]}\end{tabular} & \begin{tabular}[t]{@{}l@{}}$-0.005$ E\\{\scriptsize[-0.027, 0.019]}\end{tabular} & \begin{tabular}[t]{@{}l@{}}$+0.017$ E\\{\scriptsize[-0.002, 0.036]}\end{tabular} & \begin{tabular}[t]{@{}l@{}}$+0.006$ E\\{\scriptsize[-0.019, 0.032]}\end{tabular} \\
H16c pointer (B) & \begin{tabular}[t]{@{}l@{}}$+0.027$ I\\{\scriptsize[0.004, 0.052]}\end{tabular} & \begin{tabular}[t]{@{}l@{}}$+0.007$ E\\{\scriptsize[-0.014, 0.028]}\end{tabular} & \begin{tabular}[t]{@{}l@{}}$-0.009$ E\\{\scriptsize[-0.028, 0.009]}\end{tabular} & \begin{tabular}[t]{@{}l@{}}$+0.008$ E\\{\scriptsize[-0.012, 0.028]}\end{tabular} \\
H15c clutter (B) & \begin{tabular}[t]{@{}l@{}}$-0.004$ E\\{\scriptsize[-0.028, 0.021]}\end{tabular} & \begin{tabular}[t]{@{}l@{}}$+0.008$ E\\{\scriptsize[-0.018, 0.033]}\end{tabular} & \begin{tabular}[t]{@{}l@{}}$-0.008$ E\\{\scriptsize[-0.031, 0.014]}\end{tabular} & \begin{tabular}[t]{@{}l@{}}$-0.005$ E\\{\scriptsize[-0.026, 0.017]}\end{tabular} \\
\bottomrule
\end{tabular}
\end{table*}

\begin{table}[t]
\centering
\footnotesize
\caption{Study 3 Part B (Qwen2.5-VL-7B, single turn, 496 evaluation items) accuracy and contrasts by budget. Controls (\cond{\_shifted}) exist for 420 items. Generated by \texttt{paper/scripts/study3\_tables.py}.}
\label{tab:study3-whitebox}
\begin{tabular}{@{}lll@{}}
\toprule
 & Low (0.65 MP) & High (4.19 MP) \\
\midrule
\cond{full\_image} & 0.395 & 0.504 \\
\cond{boxed\_full} & 0.393 & 0.526 \\
\cond{masked\_full} & 0.452 & 0.585 \\
\cond{crop\_lowres} & 0.647 & 0.631 \\
\cond{oracle\_crop} & 0.641 & 0.657 \\
\cond{iso\_target} & 0.397 & 0.510 \\
\cond{iso\_shifted} & 0.352 & 0.333 \\
\cond{steer\_target} & 0.415 & 0.524 \\
\cond{steer\_shifted} & 0.390 & 0.469 \\
\cond{patch\_target} & 0.425 & 0.544 \\
\cond{patch\_shifted} & 0.383 & 0.495 \\
\midrule
Gate G: oracle $-$ full & \begin{tabular}[t]{@{}l@{}}$+0.246$\\{\scriptsize[0.198, 0.292]}\end{tabular} & \begin{tabular}[t]{@{}l@{}}$+0.153$\\{\scriptsize[0.107, 0.200]}\end{tabular} \\
oracle $-$ \cond{crop\_lowres} & \begin{tabular}[t]{@{}l@{}}$-0.006$\\{\scriptsize[-0.026, 0.014]}\end{tabular} & \begin{tabular}[t]{@{}l@{}}$+0.026$\\{\scriptsize[0.002, 0.050]}\end{tabular} \\
\cond{crop\_lowres} $-$ masked & \begin{tabular}[t]{@{}l@{}}$+0.196$\\{\scriptsize[0.149, 0.240]}\end{tabular} & \begin{tabular}[t]{@{}l@{}}$+0.046$\\{\scriptsize[0.006, 0.087]}\end{tabular} \\
H19: isolated $-$ full & \begin{tabular}[t]{@{}l@{}}$+0.002$\\{\scriptsize[-0.030, 0.034]}\end{tabular} & \begin{tabular}[t]{@{}l@{}}$+0.006$\\{\scriptsize[-0.022, 0.032]}\end{tabular} \\
H20: steer target $-$ shifted & \begin{tabular}[t]{@{}l@{}}$+0.010$\\{\scriptsize[-0.017, 0.036]}\end{tabular} & \begin{tabular}[t]{@{}l@{}}$+0.052$\\{\scriptsize[0.010, 0.095]}\end{tabular} \\
H20: steer target $-$ full & \begin{tabular}[t]{@{}l@{}}$+0.020$\\{\scriptsize[-0.002, 0.044]}\end{tabular} & \begin{tabular}[t]{@{}l@{}}$+0.020$\\{\scriptsize[-0.016, 0.056]}\end{tabular} \\
H21 encoder: patch target $-$ shifted & \begin{tabular}[t]{@{}l@{}}$+0.036$\\{\scriptsize[0.000, 0.071]}\end{tabular} & \begin{tabular}[t]{@{}l@{}}$+0.048$\\{\scriptsize[0.017, 0.081]}\end{tabular} \\
\bottomrule
\end{tabular}
\end{table}

\begin{figure}[t]
\centering
\includegraphics[width=\linewidth]{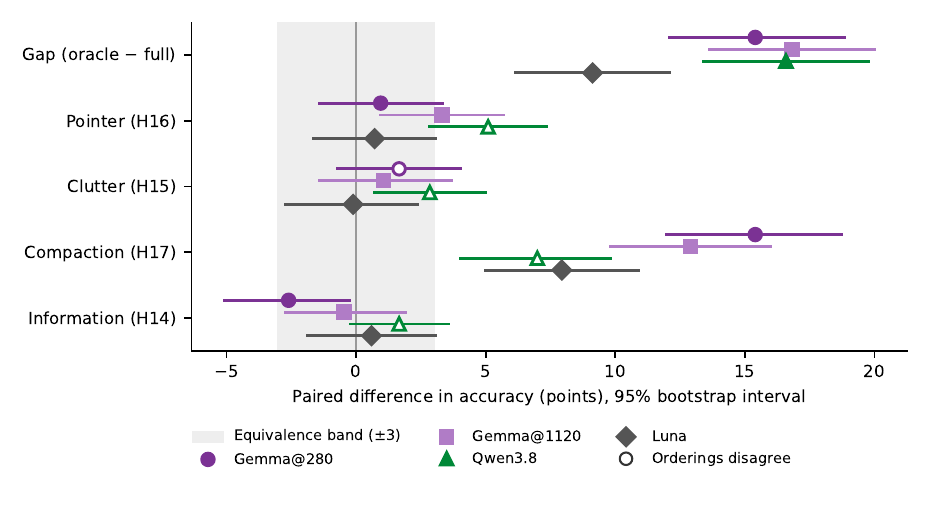}
\caption{Study~3 Part~A: the crop's gain (top row) and its registered decomposition (ordering A) by arm. The four shares sum to the gap. Open markers: the two orderings disagree on that share; compaction and information are checked against ordering B's combined resolution share. Every Qwen3.8 share is order-dependent. Grey band: the $\pm$3-point equivalence region. Generated by \texttt{paper/scripts/fig\_study3.py} from the locked run's \texttt{analysis.json}.}
\label{fig:study3}
\end{figure}

\paragraph{The crop helps by compaction, not by pixel information.}
At Gemma@280 the oracle crop beats the full image by $+0.154$ $[0.121, 0.188]$. Ordering A splits this gap into pointer $+0.009$, clutter $+0.017$, compaction $+0.154$ $[0.120, 0.187]$ and information $-0.026$ $[-0.051, -0.002]$, so compaction carries the whole gap. The same pixels, enlarged until the target fills the frame, are answered at 0.616, against 0.462 when they sit at their original size inside a grey field. Compaction is positive and supported in every arm (H17): $+0.129$ for Gemma@1120, $+0.070$ for Qwen3.8 and $+0.079$ for Luna. On the half of items with the most degradation ($f \le 0.30$), Gemma@280's compaction rises to $+0.273$ $[0.223, 0.325]$. Of the 181 items the oracle crop rescues for Gemma@280, the low-resolution crop also rescues 84\%, while the masked image rescues 26\% and the boxed image 22\%.

\paragraph{Information runs the wrong way at Gemma@280, and adds nothing measurable elsewhere.}
The preregistration predicted, at 0.65, that the oracle crop would beat the low-resolution crop at Gemma@280 by at least 5 points (H14). Instead the low-resolution crop is \emph{better}, by $0.026$ $[0.002, 0.051]$ (66 items to 44; unadjusted $p=0.045$, Holm $p=0.18$). This is inconclusive under the registered rule: it is neither a 5-point gain nor within $\pm 3$ with an interval spanning 0. The reversal is larger where $f$ is small ($-0.038$ $[-0.071, -0.005]$ for $f \le 0.30$). The oracle crop's extra detail therefore adds nothing for the planner whose budget the control was matched to. Nor does it add anything measurable for the three arms that encode the full image at higher resolution than the low-resolution crop keeps: information is equivalent for Gemma@1120 ($-0.005$), Qwen3.8 ($+0.017$) and Luna ($+0.006$).

\paragraph{Pointer and clutter are small.}
A drawn box (H16) and the removal of the surround (H15) each add at most a few points. Both are equivalent at Gemma@280 and for Luna, and clutter is equivalent at Gemma@1120, where the pointer is $+0.033$ $[0.011, 0.057]$ (inconclusive). Qwen3.8's pointer, $+0.051$ $[0.028, 0.073]$, is the only supported pointer or clutter contrast; its clutter is $+0.028$ $[0.007, 0.050]$ (inconclusive). Blurring the surround instead of greying it changes nothing ($|\Delta| \le 0.019$, no interval excludes 0), so the grey field's unusual statistics do not drive the masked condition.

\paragraph{The shares are order-dependent for Qwen3.8, and in part for Gemma@280.}
The two orderings agree on every share for Gemma@1120 and Luna. They disagree on Gemma@280's clutter (A $+0.017$, B $-0.004$; the difference's interval $[-0.013, 0.053]$ includes 0, but the signs differ), and on all three of Qwen3.8's shares (Appendix~\ref{app:study3-details}). Qwen3.8's pointer and clutter shares are therefore order-dependent, and the registered ordering-A values should not be read as properties of the model. One post-hoc reading: ordering A starts from the full image, where Qwen3.8 asks for another crop 75 times, and its first step, to the boxed image (26 re-requests), absorbs much of that difference; ordering B's first step absorbs it into resolution instead. This is a reading, not a test. Averaged over the two orderings, resolution remains the largest share in every arm, and pointer and clutter stay within about 2 points (Appendix~\ref{app:study3-details}).

\paragraph{The budget does not move the mechanism.}
Raising Gemma's budget from 280 to 1,120 tokens raises every condition by 3--7 points but leaves the structure in place. The gap does not shrink: it is $+0.168$ at 1,120 against $+0.154$ at 280, a difference-in-differences of $-0.014$ $[-0.055, 0.025]$ (H18a, falsified). The pointer and clutter difference-in-differences ($-0.024$ and $+0.006$) are within $\pm 3$ points (H18b, supported). The preregistration also predicted that information would dominate at 280 tokens and clutter or pointing at 1,120 (H18c). Instead information is smaller than the larger of the other two at both budgets ($-0.043$ $[-0.077, -0.008]$ and $-0.038$ $[-0.071, -0.004]$), so that prediction is falsified. The higher budget also raises the no-tool baseline, \cond{direct\_one\_turn}, by $+0.046$ $[0.015, 0.077]$.

\paragraph{Across planners (descriptive, model-confounded).}
Compaction is larger for Gemma@280 than for Luna ($+0.075$ $[0.030, 0.117]$) and Qwen3.8 ($+0.084$ $[0.043, 0.126]$). For Gemma@1120 and Qwen3.8 it is smallest on the items whose native image already fits the planner's budget (information gap $\rho < 2$): $+0.070$ $[0.011, 0.134]$ and $+0.037$ $[-0.014, 0.088]$, against $+0.150$ and $+0.081$ for $2 \le \rho \le 8$. On Qwen3.8's $\rho<2$ items the pointer is $+0.083$ $[0.042, 0.130]$. Gemma@280 has no item with $\rho<2$.

\subsection{Part B: inside Qwen2.5-VL-7B}
\label{sec:study3-whitebox}
Part~B runs Qwen2.5-VL-7B \citep{bai2025qwen25vl}, Study~2's primary grounder, in HF transformers. It is single-turn, with the answer read from the option-letter logits, on ZoomBench's 620 multiple-choice items (124 calibration, 496 evaluation), at two budgets: 0.65 megapixels (Gemma@280's pixel count) and 4.19 megapixels (Qwen3.8's). Visual tokens enter its language model only at the input, so isolating, steering and patching them is well defined. The model is not one of the planners, so Part~B shows a mechanism in one model, not the planners' mechanism. Table~\ref{tab:study3-whitebox} gives the numbers, from \nolinkurl{output/mechanism_whitebox_run_20261111/analysis.json}.

The behavioral gap exists in this model too. Oracle minus full is $+0.246$ $[0.198, 0.292]$ at the low budget and $+0.153$ $[0.107, 0.200]$ at the high budget, so both budgets pass the registered gate~G. Compaction replicates. At the low budget the low-resolution crop matches the oracle ($-0.006$ $[-0.026, 0.014]$), as in Part~A. At the high budget a small information component appears: the oracle beats the low-resolution crop by $+0.026$ $[0.002, 0.050]$ (exact $p=0.053$), against compaction of $+0.046$ $[0.006, 0.087]$.

Isolating the target inside the language model does nothing. Blocking every text position from the image tokens outside the box (attention sinks excepted) moves accuracy by $+0.002$ and $+0.006$, recovering 1\% and 4\% of the gap, so H19 is inconclusive at both budgets. The intervention does act: isolating a shifted region instead costs $0.157$ at the high budget. Masking the image itself recovers 23\% and 53\%, so the registered low-information reading (E1), which requires both recoveries to be at most 10\%, does not apply.

Steering attention is weak. At the low budget, steering to the target beats steering to a shifted region by $+0.010$ $[-0.017, 0.036]$ (H20, falsified). At the high budget the margin is $+0.052$ $[0.010, 0.095]$ ($p=0.023$), which just meets the support rule. But steering the target beats \emph{no} steering by only $+0.020$ $[-0.016, 0.056]$. Most of the contrast comes from shifted steering scoring below the unsteered image: 0.469 on the 420 items with a control, against 0.504 for the full image on all 496.

The interference sits in the encoder outputs (H21). Replacing the target's image tokens in the full pass with those from the masked pass, which were encoded without the surround, beats the matched shifted patch by $+0.036$ $[0.000, 0.071]$ and $+0.048$ $[0.017, 0.081]$; the same isolation in the language model gives $+0.002$ and $+0.006$. Attention to the box does not track correctness: the enrichment of attention on the target region predicts correctness at chance (AUC 0.496 and 0.487). The registered evidence readout turned out to be uninformative and is not used (Appendix~\ref{app:study3-details}).

\subsection{What Study 3 shows}
Across four planner $\times$ budget arms and a white-box model, the crop helps mainly because the target fills the frame. The same pixel information at its original size inside the full frame, masked or boxed, recovers little. The extra detail of a full-resolution crop adds nothing measurable in the black box, and about 3 points in the white box at its high budget. This is neither the information account (E1), which the design favoured for low-budget planners, nor attention (E3): isolating or steering attention inside the language model does little, while context-free encoder outputs help. The closest account is the encoder: a small target among many visual tokens is encoded worse than the same target filling the image, and the language model cannot recover what the encoder did not deliver. A higher visual budget raises every condition but does not shrink the gap or change its composition. Three limits apply. The low-resolution crop is matched to Gemma@280's encoding only, so for the other arms it tests Gemma@280's information, not each planner's own. The distractors are random regions, not matched objects. And the decomposition's pointer and clutter shares are order-dependent for Qwen3.8.

\paragraph{Relation to prior accounts.}
The compaction result replicates, for VQA and four planner $\times$ budget arms, what \citet{shi2026smallobjects} found for GPT-5.6 in small-object detection: enlargement without new detail carries the gain. The other model in their ablation, Claude Sonnet 5.5, gained significantly only from native pixels, so this is not universal. In the black box we do not support the clutter account of HiDe \citep{liu2025hide}: masking the surround adds a few points at most. In Part~B, on HiDe's model family, masking the image recovers 23\% and 53\% of the gap, so for Qwen2.5-VL-7B clutter matters more. The budget result runs against \citet{hu2026answerknows}, whose zoom gain falls as the per-view budget rises. Their benchmarks are text-rich, and their largest gains come at information gaps $\rho > 18$, which our items rarely reach: at 280 tokens every usable item has $\rho \ge 2$ and 203 have $\rho > 8$, and at 1,120 tokens 186 have $\rho < 2$ and 8 exceed 8. Within Gemma@1120, compaction is smaller on the $\rho < 2$ items ($+0.070$ against $+0.150$), which agrees with their trend. Finally, Part~B's encoder-side reading conflicts with VELens \citep{veikherman2026encoded}, which attributes most Qwen2.5-VL-7B errors to the language model's use of encoded evidence; its readout and task differ from ours.

\section{Discussion}
\label{sec:discussion}

When a training-free planner crops an image and looks again, what makes it more accurate? In our pipelines it is the pixels that come back. We tested every other thing a tool call changes, and none of them carries the gain: the extra turn, a second look at the full image, a crop shifted off the target, a black image, the planner's call text, the grounder's label (mostly the planner's own query echoed back) and the grounder's box coordinates. Replaying Qwen3.8's own short pre-call reasoning added no accuracy either, and the oracle crop still added 12.8 points on top of it. The planners also behave as if they look: after an uninformative return, Gemma and Qwen3.8 often ask for another crop instead of answering. The result holds as preregistered in Study~1, for Gemma on V$^*$'s attribute questions, and in Study~2, for three planners on ZoomBench, where it also survives restricting the comparison to items on which both conditions were answered (post hoc). It does not extend to TreeBench, where the effect is small and mostly not established. ZoomBench's questions were also written from the crops, which favors the crop. The claim is therefore limited to questions a single region can answer, and it is not established for all of them: TreeBench's single-box items show no larger effect than its multi-box items.

This is the opposite of what several audits of trained tool-use agents report. There, the returned pixels add little \citep{shao2026textcall,liu2025faithfulness,guo2026withtools}, and the text around a call often carries most of the signal \citep{shao2026textcall,liu2025faithfulness}. It agrees with the Illusion audit \citep{wang2026illusion}, in which corrupting the returned crops collapses the accuracy of Mini-o3 and Qwen3-VL, two tool-trained models that, like our Gemma and Qwen3.8 planners, often call again when a return is uninformative. We read our result as extending that finding to pipelines whose evidence comes from a separate grounder, tested with more controls. We do not read it as a new dichotomy between trained and training-free systems. The same audit finds both patterns among trained models; the contrast with the other audits is across papers, not one we tested; our planners are not fine-tuned for this pipeline, but they are post-trained tool users; and on TreeBench our results look like the audits that find little pixel effect. The mixed picture raises a question worth testing directly: does training on tool-use traces teach a model to answer from its own text instead of looking? If it does, the same planner audited by frozen replay before and after such training should lose its dependence on the returned pixels. That would be a model learning to treat vision as an input to language rather than as evidence.

Why do the pixels help? Our working claim was that it depends on the planner's visual budget: at a low budget the crop restores detail the full image loses, and at a high one it removes clutter or points at the target. Study~3 says otherwise. The same pixel information, enlarged until the target fills the frame, does as well as the full-resolution crop in every arm. Enlargement alone, against the same pixels left at their original size, is the largest part of the gain in every arm, and all of it for Gemma at 280 tokens: 15.4 of 15.4 points there, 12.9 of 16.8 at 1,120 tokens, 7.0 of 16.6 for Qwen3.8 and 7.9 of 9.1 for Luna. For the planners, the extra detail adds nothing measurable. We predicted, at 0.65, that the full-resolution crop would beat the detail-matched crop for Gemma at 280 tokens; it was 2.6 points worse (inconclusive by our rule), and the two are equivalent in the other three arms. Pointing at the target and removing the clutter add a few points at most, and Qwen3.8's shares of these depend on the order of the decomposition. Quadrupling Gemma's budget raises every condition by 3--7 points without shrinking the gap, so within Gemma, between 280 and 1,120 tokens, the budget does not moderate the gain; across planners that question remains unresolved (\S\ref{sec:study2}). Inside Qwen2.5-VL-7B, isolating the target's tokens in the language model recovers 1\% and 4\% of the gap, and steering attention to it does little, while patching in target tokens encoded without their surround beats a matched shifted patch by 3.6 and 4.8 points, and at the high budget the full-resolution crop's extra detail adds about 3 points. The simplest reading is that the encoder represents a small target among many visual tokens worse than the same target filling the image, and the language model cannot recover what the encoder did not deliver. That reading rests on one white-box model, which is not one of the planners. The compaction result is also not new in kind: \citet{shi2026smallobjects} found it for GPT-5.6 in small-object detection, while the other model in their ablation, Claude Sonnet 5.5, gained significantly only from native pixels. What we add is a preregistered test for visual question answering across planners and budgets, and the encoder-patching evidence.

Taken together, the two studies put the effect on the visual side. On ZoomBench the language around the call adds no accuracy, and for some planners it costs some; the gain comes from how the image is presented to the encoder. In these models, looking again works mainly because it changes what the encoder sees, not because the model gains information or attends better. If that holds beyond these models, the place to improve is the encoder and how images reach it, more than training the language model to call tools. For anyone building such a pipeline now, the grounder sets the size of the gain. With Luna as the planner, Florence-2's crop beat the full image by 3.9 points against 7.2 for Qwen2.5-VL's, and on TreeBench, where half of Florence-2's boxes miss the target, its crop did 8.6 points worse than a black image. The oracle box matches the grounder's on average and helps only where the grounder misses. On ZoomBench a grounded crop beats a 2$\times$2 tiling, but the tiles magnify only about 1.1-fold, so this is not a fair test of choosing a region against zooming everywhere.

Frozen replay is what made these questions cheap to ask. It fixes everything up to the tool call and changes only what comes back, so a difference between two image returns is caused by the return. On a 211-item subset it showed no detectable drift from end-to-end runs, though the intervals allow up to about 8 points, and Luna's entire Study~2 run cost \$21.75. Nothing in the method is specific to cropping. Any system that acts, receives an observation and acts again can be audited the same way, by replacing the observation and holding the rest fixed. Embodied agents, whose observations are camera frames, are where we most want to know whether the model is looking.

\section{Limitations}
\label{sec:limits}

\paragraph{Synthetic histories.} Frozen replay trades ecological validity for attribution. The answer history is synthesized: the call arguments are redacted and the tool text is generic. A model may treat it differently from a history it produced itself. Image conditions share the same history, so this cannot explain differences among them. Text-only conditions differ structurally (\S\ref{sec:method}), which limits contrasts between a text-only and an image condition. Study~2's end-to-end subset measures the drift.

\paragraph{One crop.} Each item gets exactly one tool call and one region. We make no claim about iterative refinement. Questions that need two regions, such as relative positions, are poorly served by design: Study~1's null result there is expected, not a failure of the method.

\paragraph{The scaffold.} The localization query often names the attribute it looks for (``the blue glove''), so \cond{scaffold\_only} can carry the planner's first-look guess. The query string carries no reasoning, unlike TextCall's scaffold; Study~2b adds the reasoning for the one planner that produces it before calling.

\paragraph{Planners differ in more than budget.} Gemma and Qwen3.8 differ in family, generation and size as well as in visual budget, and the registered H13 control is degraded for the native-resolution planner (\S\ref{sec:study2-results}). Study~3 manipulates budget within Gemma (280 and 1,120 tokens), but not across a wider range or within the other planners. Gemma runs at 280 tokens, its pinned default, where its direct answer on ZoomBench is weaker than the grounder's own; conclusions about Gemma are conclusions about that configuration.

\paragraph{Grounders.} Study~2's two grounders are both Qwen models, and Qwen3.8 shares their family. Study~2b adds a non-Qwen grounder for one planner.

\paragraph{Decoding and loops.} The local planners decode greedily, for comparability. Luna uses the API's default sampling, because it rejects a temperature setting, so its results carry sampling noise that the local planners' do not. Gemma's thinking sometimes falls into repetition loops that run to the token cap, and these answers count as incorrect.

\paragraph{Intention-to-treat and re-requests.} A planner that asks for another crop instead of answering is scored incorrect. This is the registered rule, and it reflects deployment, where a second call would cost another round trip. It inflates contrasts against uninformative returns, so we also report complete-case contrasts (Table~\ref{tab:complete-case}).

\paragraph{Study~3's decomposition.} Its images are built from ground-truth boxes, so it explains the oracle crop's gain, not the selected crop's. \cond{crop\_lowres} matches Gemma@280's encoding, so for the other arms it tests Gemma@280's information, not each planner's own. The distractors are random regions, not matched objects. A sequential decomposition's shares depend on the order of the steps when factors interact; we report two orderings, and for Qwen3.8 they disagree. Part~B's model, Qwen2.5-VL-7B, is not one of the planners, and its interventions are single-turn. Study~3 uses ZoomBench only.

\paragraph{Benchmarks.} V$^*$ is near-saturated for frontier models and was used only in Study~1. ZoomBench's questions were proposed by a strong multimodal model looking at the cropped region, then verified by annotators \citep{wei2026zwz}. Its targets are therefore by construction answerable from the crop, which favors the crop conditions. It may explain part of the gap between ZoomBench and TreeBench, whose questions were collected differently. TreeBench is small, and its results vary with the evaluation harness.

\paragraph{Image licensing.} V$^*$ and TreeBench images come from SA-1B \citep{kirillov2023sam}, released for research use. ZoomBench's authors list SA-1B and five other datasets as its image sources \citep{wei2026zwz}. The only benchmark images reproduced here are the three ZoomBench items in Figure~\ref{fig:examples}, none from SA-1B, credited in its caption to ZoomBench and its source datasets; ZoomBench does not record the source of each image. The released artifacts contain no benchmark images.

\paragraph{Literature search.} Our novelty claims rest on searches of arXiv, Semantic Scholar and the web through 11 November 2026 (Studies~1--2) and 15 November 2026 (Study~3); the Study~3 search did not traverse citation graphs. Recent conference submissions and citation records were incompletely indexed, and some papers were not available in full.

\section*{AI Disclosure Statement}
This project used generative AI substantially. AI agents built on Anthropic's Claude models, running in Claude Code, did the following under the author's direction: proposed and drafted the study designs and preregistration documents; wrote the experimental harness and analysis code; ran the experiments and analyses; searched and summarized the literature, including the novelty checks behind Section~\ref{sec:related}; drafted interpretations of the results; and drafted and edited the manuscript. The author set the research direction, made the decisions attributed to him in the released decision log, and is responsible for all content. Every number in the paper is generated from, or checked against, the locked runs' analysis files, and every cited source was opened and checked. The vision-language models evaluated in the studies are subjects of the research, described in Section~\ref{sec:method}.

\bibliographystyle{plainnat}
\bibliography{refs}

\begin{thebibliography}{70}
\providecommand{\natexlab}[1]{#1}
\providecommand{\url}[1]{\texttt{#1}}
\expandafter\ifx\csname urlstyle\endcsname\relax
  \providecommand{\doi}[1]{doi: #1}\else
  \providecommand{\doi}{doi: \begingroup \urlstyle{rm}\Url}\fi

\bibitem[Abhinandan et~al.(2026)Abhinandan, Galeotti, Ramanan, and
  Gare]{abhinandan2026asktwice}
Rakshanda~Hassan Abhinandan, John Galeotti, Deva Ramanan, and
  Gautam~Rajendrakumar Gare.
\newblock {Ask Twice, Look Twice: Prompt Echoing Resolves the Question-First
  Paradox in Vision-Language Models}.
\newblock \emph{arXiv preprint arXiv:2607.15565}, 2026.

\bibitem[AlHamidi et~al.(2026)AlHamidi, Khanbayov, Serpedin, and
  Kurban]{alhamidi2026carve}
Rama AlHamidi, Rasul Khanbayov, Erchin Serpedin, and Hasan Kurban.
\newblock {Counterfactual Sensitivity Is Not Repairability: Auditing Replay
  Probes for Video Evidence}.
\newblock \emph{arXiv preprint arXiv:2608.15685}, 2026.

\bibitem[Bai et~al.(2025{\natexlab{a}})Bai, Cai, Chen, Chen, Chen, Cheng, Deng,
  Ding, Gao, Ge, Ge, Guo, Huang, Huang, Huang, Hui, Jiang, Li, Li, Li, Li, Lin,
  Lin, Liu, Liu, Liu, Liu, Liu, Liu, Lu, Luo, Lv, Men, Meng, Ren, Ren, Song,
  Sun, Tang, Tu, Wan, Wang, Wang, Wang, Wang, Xie, Xu, Xu, Xu, Yang, Yang,
  Yang, Yang, Yu, Zhang, Zhang, Zhang, Zheng, Zhong, Zhou, Zhou, Zhou, Zhu, and
  Zhu]{bai2025qwen3vl}
Shuai Bai, Yuxuan Cai, Ruizhe Chen, Keqin Chen, Xionghui Chen, Zesen Cheng,
  Lianghao Deng, Wei Ding, Chang Gao, Chunjiang Ge, Wenbin Ge, Zhifang Guo,
  Qidong Huang, Jie Huang, Fei Huang, Binyuan Hui, Shutong Jiang, Zhaohai Li,
  Mingsheng Li, Mei Li, Kaixin Li, Zicheng Lin, Junyang Lin, Xuejing Liu,
  Jiawei Liu, Chenglong Liu, Yang Liu, Dayiheng Liu, Shixuan Liu, Dunjie Lu,
  Ruilin Luo, Chenxu Lv, Rui Men, Lingchen Meng, Xuancheng Ren, Xingzhang Ren,
  Sibo Song, Yuchong Sun, Jun Tang, Jianhong Tu, Jianqiang Wan, Peng Wang,
  Pengfei Wang, Qiuyue Wang, Yuxuan Wang, Tianbao Xie, Yiheng Xu, Haiyang Xu,
  Jin Xu, Zhibo Yang, Mingkun Yang, Jianxin Yang, An~Yang, Bowen Yu, Fei Zhang,
  Hang Zhang, Xi~Zhang, Bo~Zheng, Humen Zhong, Jingren Zhou, Fan Zhou, Jing
  Zhou, Yuanzhi Zhu, and Ke~Zhu.
\newblock {Qwen3-VL Technical Report}.
\newblock \emph{arXiv preprint arXiv:2511.21631}, 2025{\natexlab{a}}.

\bibitem[Bai et~al.(2025{\natexlab{b}})Bai, Chen, Liu, Wang, Ge, Song, Dang,
  Wang, Wang, Tang, Zhong, Zhu, Yang, Li, Wan, Wang, Ding, Fu, Xu, Ye, Zhang,
  Xie, Cheng, Zhang, Yang, Xu, and Lin]{bai2025qwen25vl}
Shuai Bai, Keqin Chen, Xuejing Liu, Jialin Wang, Wenbin Ge, Sibo Song, Kai
  Dang, Peng Wang, Shijie Wang, Jun Tang, Humen Zhong, Yuanzhi Zhu, Mingkun
  Yang, Zhaohai Li, Jianqiang Wan, Pengfei Wang, Wei Ding, Zheren Fu, Yiheng
  Xu, Jiabo Ye, Xi~Zhang, Tianbao Xie, Zesen Cheng, Hang Zhang, Zhibo Yang,
  Haiyang Xu, and Junyang Lin.
\newblock {Qwen2.5-VL Technical Report}.
\newblock \emph{arXiv preprint arXiv:2502.13923}, 2025{\natexlab{b}}.

\bibitem[Bousselham et~al.(2026)Bousselham, Caron, Nagrani, and
  Schmid]{bousselham2026loci}
Walid Bousselham, Mathilde Caron, Arsha Nagrani, and Cordelia Schmid.
\newblock {LOCI: A Locator-Critic with Refinement Loop}.
\newblock \emph{arXiv preprint arXiv:2608.30959}, 2026.

\bibitem[Changpinyo et~al.(2021)Changpinyo, Sharma, Ding, and
  Soricut]{changpinyo2021cc12m}
Soravit Changpinyo, Piyush Sharma, Nan Ding, and Radu Soricut.
\newblock {Conceptual 12M: Pushing Web-Scale Image-Text Pre-Training To
  Recognize Long-Tail Visual Concepts}.
\newblock \emph{arXiv preprint arXiv:2102.08981}, 2021.

\bibitem[Chen et~al.(2026)Chen, Liu, Chen, Chen, Xuan, Yang, Hu, and
  Lu]{chen2026visualneedle}
Jingru Chen, Yiming Liu, Mingtao Chen, Sijie Chen, Richeng Xuan, Liang Yang,
  Zhichao Hu, and Fanyang Lu.
\newblock {VisualNeedle: Benchmarking Active Visual Search in Information-Dense
  Scenes}.
\newblock \emph{arXiv preprint arXiv:2605.26380}, 2026.

\bibitem[Chen et~al.(2022)Chen, Hu, Yu, Thomas, Feng, Hou, McCullough, Ren, and
  Soibelman]{chen2022stpls3d}
Meida Chen, Qingyong Hu, Zifan Yu, Hugues Thomas, Andrew Feng, Yu~Hou, Kyle
  McCullough, Fengbo Ren, and Lucio Soibelman.
\newblock {STPLS3D: A Large-Scale Synthetic and Real Aerial Photogrammetry 3D
  Point Cloud Dataset}.
\newblock \emph{arXiv preprint arXiv:2203.09065}, 2022.

\bibitem[Chuang et~al.(2025)Chuang, Li, Wang, Yeh, Lyu, Raghavendra, Glass,
  Huang, Weston, Zettlemoyer, Chen, Liu, Xie, tau Yih, Li, and
  Xu]{chuang2025metaclip2}
Yung-Sung Chuang, Yang Li, Dong Wang, Ching-Feng Yeh, Kehan Lyu, Ramya
  Raghavendra, James Glass, Lifei Huang, Jason Weston, Luke Zettlemoyer, Xinlei
  Chen, Zhuang Liu, Saining Xie, Wen tau Yih, Shang-Wen Li, and Hu~Xu.
\newblock {Meta CLIP 2: A Worldwide Scaling Recipe}.
\newblock \emph{arXiv preprint arXiv:2507.22062}, 2025.

\bibitem[Dalal et~al.(2025)Dalal, Vashishtha, Mishra, Kim, Kanda, Ha, Lazebnik,
  Ji, and Jain]{dalal2025attwarp}
Dwip Dalal, Gautam Vashishtha, Utkarsh Mishra, Jeonghwan Kim, Madhav Kanda,
  Hyeonjeong Ha, Svetlana Lazebnik, Heng Ji, and Unnat Jain.
\newblock {Constructive Distortion: Improving MLLMs with Attention-Guided Image
  Warping}.
\newblock \emph{arXiv preprint arXiv:2510.09741}, 2025.

\bibitem[Fu et~al.(2025)Fu, Bonnen, Guillory, and Darrell]{fu2025hidden}
Stephanie Fu, Tyler Bonnen, Devin Guillory, and Trevor Darrell.
\newblock {Hidden in plain sight: VLMs overlook their visual representations}.
\newblock \emph{arXiv preprint arXiv:2506.08008}, 2025.

\bibitem[{Google DeepMind}(2026)]{gemma4card}
{Google DeepMind}.
\newblock Gemma 4 31b instruction-tuned model card.
\newblock \url{https://huggingface.co/google/gemma-4-31B-it}, 2026.

\bibitem[Gröpl et~al.(2026)Gröpl, Jung, Kim, Pollefeys, and
  Hong]{gropl2026entropygrad}
Marcel Gröpl, Jaewoo Jung, Seungryong Kim, Marc Pollefeys, and Sunghwan Hong.
\newblock {Entropy-Gradient Grounding: Training-Free Evidence Retrieval in
  Vision-Language Models}.
\newblock \emph{arXiv preprint arXiv:2604.08456}, 2026.

\bibitem[Guo et~al.(2026)Guo, Yu, Chen, Wang, Li, Zhao, Liu, Wang, and
  Liao]{guo2026withtools}
Jiawei Guo, Donglei Yu, Yu~Chen, Xiang Wang, Shuai Li, Xinpei Zhao, Huaxing
  Liu, Qinghao Wang, and Minpeng Liao.
\newblock {With Tools or Because of Tools? Tracing Capability Gains in
  Multimodal Agents}.
\newblock \emph{arXiv preprint arXiv:2606.02357}, 2026.

\bibitem[Hou et~al.(2025)Hou, Xu, Biyani, Li, Liu, Hollon, and
  Wang]{hou2025codev}
Xinhai Hou, Shaoyuan Xu, Manan Biyani, Moyan Li, Jia Liu, Todd~C. Hollon, and
  Bryan Wang.
\newblock {CodeV: Code with Images for Faithful Visual Reasoning via Tool-Aware
  Policy Optimization}.
\newblock \emph{arXiv preprint arXiv:2511.19661}, 2025.

\bibitem[Hu et~al.(2024)Hu, Shi, Fu, Roth, Ostendorf, Zettlemoyer, Smith, and
  Krishna]{hu2024sketchpad}
Yushi Hu, Weijia Shi, Xingyu Fu, Dan Roth, Mari Ostendorf, Luke Zettlemoyer,
  Noah~A Smith, and Ranjay Krishna.
\newblock {Visual Sketchpad: Sketching as a Visual Chain of Thought for
  Multimodal Language Models}.
\newblock \emph{arXiv preprint arXiv:2406.09403}, 2024.

\bibitem[Hu et~al.(2026)Hu, Xu, and Hu]{hu2026answerknows}
Zhensheng Hu, Guanglong Xu, and Guanqiang Hu.
\newblock {Zoom Where the Answer Looks: Cross-Resolution Self-Distillation for
  MLLMs under Visual-Token Budgets}.
\newblock \emph{arXiv preprint arXiv:2610.32664}, 2026.

\bibitem[Kirillov et~al.(2023)Kirillov, Mintun, Ravi, Mao, Rolland, Gustafson,
  Xiao, Whitehead, Berg, Lo, Dollár, and Girshick]{kirillov2023sam}
Alexander Kirillov, Eric Mintun, Nikhila Ravi, Hanzi Mao, Chloe Rolland, Laura
  Gustafson, Tete Xiao, Spencer Whitehead, Alexander~C. Berg, Wan-Yen Lo, Piotr
  Dollár, and Ross Girshick.
\newblock {Segment Anything}.
\newblock \emph{arXiv preprint arXiv:2304.02643}, 2023.

\bibitem[Krishna et~al.(2016)Krishna, Zhu, Groth, Johnson, Hata, Kravitz, Chen,
  Kalantidis, Li, Shamma, Bernstein, and Li]{krishna2016visualgenome}
Ranjay Krishna, Yuke Zhu, Oliver Groth, Justin Johnson, Kenji Hata, Joshua
  Kravitz, Stephanie Chen, Yannis Kalantidis, Li-Jia Li, David~A. Shamma,
  Michael~S. Bernstein, and Fei-Fei Li.
\newblock {Visual Genome: Connecting Language and Vision Using Crowdsourced
  Dense Image Annotations}.
\newblock \emph{arXiv preprint arXiv:1602.07332}, 2016.

\bibitem[Lee et~al.(2025)Lee, Choi, Choi, Kim, and Kim]{lee2025ecp}
Jaeseong Lee, Yeeun Choi, Heechan Choi, Hanjung Kim, and Seonjoo Kim.
\newblock {A Training-Free, Task-Agnostic Framework for Enhancing MLLM
  Performance on High-Resolution Images}.
\newblock \emph{arXiv preprint arXiv:2507.10202}, 2025.

\bibitem[Li and Peng(2026)]{li2026bvs}
Geng Li and Yuxin Peng.
\newblock {BVS: Bayesian Visual Search with Multimodal Large Language Model for
  Fine-grained Perception}.
\newblock \emph{arXiv preprint arXiv:2607.03184}, 2026.

\bibitem[Li et~al.(2025{\natexlab{a}})Li, Xu, Zhao, and Peng]{li2025dyfo}
Geng Li, Jinglin Xu, Yunzhen Zhao, and Yuxin Peng.
\newblock {DyFo: A Training-Free Dynamic Focus Visual Search for Enhancing LMMs
  in Fine-Grained Visual Understanding}.
\newblock \emph{arXiv preprint arXiv:2504.14920}, 2025{\natexlab{a}}.

\bibitem[Li et~al.(2025{\natexlab{b}})Li, Meng, Lin, Luo, Tian, Ma, Huang, and
  Chua]{li2025screenspotpro}
Kaixin Li, Ziyang Meng, Hongzhan Lin, Ziyang Luo, Yuchen Tian, Jing Ma, Zhiyong
  Huang, and Tat-Seng Chua.
\newblock {ScreenSpot-Pro: GUI Grounding for Professional High-Resolution
  Computer Use}.
\newblock \emph{arXiv preprint arXiv:2504.07981}, 2025{\natexlab{b}}.

\bibitem[Li et~al.(2026{\natexlab{a}})Li, Kang, Lu, Wang, Chen, Chen, and
  Wang]{li2026cvsearch}
Liupeng Li, Haoqian Kang, Zhenyu Lu, Jinpeng Wang, Bin Chen, Ke~Chen, and
  Yaowei Wang.
\newblock {CVSearch: Empowering Multimodal LLMs with Cognitive Visual Search
  for High-Resolution Image Perception}.
\newblock \emph{arXiv preprint arXiv:2605.23655}, 2026{\natexlab{a}}.

\bibitem[Li et~al.(2026{\natexlab{b}})Li, Zhan, Chen, Gong, Liu, and
  Lu]{li2026deepscan}
Yangfu Li, Hongjian Zhan, Jiawei Chen, Yuning Gong, Qi~Liu, and Yue Lu.
\newblock {DeepScan: A Training-Free Framework for Visually Grounded Reasoning
  in Large Vision-Language Models}.
\newblock \emph{arXiv preprint arXiv:2603.03857}, 2026{\natexlab{b}}.

\bibitem[Liu et~al.(2026{\natexlab{a}})Liu, Gong, Song, Chen, Liu, Lu, Zhang,
  Wei, and Wang]{liu2026fovea}
Anjie Liu, Ziqin Gong, Yan Song, Yuxiang Chen, Xiaolong Liu, Hengtong Lu, Kaike
  Zhang, Chen Wei, and Jun Wang.
\newblock {The Perceptual Bandwidth Bottleneck in Vision-Language Models:
  Active Visual Reasoning via Sequential Experimental Design}.
\newblock \emph{arXiv preprint arXiv:2605.01345}, 2026{\natexlab{a}}.

\bibitem[Liu et~al.(2026{\natexlab{b}})Liu, Wang, Qiu, Xu, Shen, and
  Cheng]{liu2026seer}
Feixiang Liu, Likun Wang, Qiang Qiu, Hui Xu, Huawei Shen, and Xueqi Cheng.
\newblock {SEER: A Self-Grounded Evidence Interface for Controlled Spatial
  Relation Classification}.
\newblock \emph{arXiv preprint arXiv:2608.03631}, 2026{\natexlab{b}}.

\bibitem[Liu et~al.(2025{\natexlab{a}})Liu, Hu, Zou, Wu, Xu, and
  Zheng]{liu2025hide}
Xianjie Liu, Yiman Hu, Yixiong Zou, Liang Wu, Jian Xu, and Bo~Zheng.
\newblock {HiDe: Rethinking The Zoom-IN method in High Resolution MLLMs via
  Hierarchical Decoupling}.
\newblock \emph{arXiv preprint arXiv:2510.00054}, 2025{\natexlab{a}}.

\bibitem[Liu et~al.(2025{\natexlab{b}})Liu, Chen, Liu, Luo, Tang, Wang, Zeng,
  Dai, Shi, Wei, Dumoulin, and Tong]{liu2025seeingnotbelieving}
Zhining Liu, Ziyi Chen, Hui Liu, Chen Luo, Xianfeng Tang, Suhang Wang, Joy
  Zeng, Zhenwei Dai, Zhan Shi, Tianxin Wei, Benoit Dumoulin, and Hanghang Tong.
\newblock {Seeing but Not Believing: Probing the Disconnect Between Visual
  Attention and Answer Correctness in VLMs}.
\newblock \emph{arXiv preprint arXiv:2510.17771}, 2025{\natexlab{b}}.

\bibitem[Liu et~al.(2025{\natexlab{c}})Liu, Pan, She, Gao, and
  Xia]{liu2025faithfulness}
Zujing Liu, Junwen Pan, Qi~She, Yuan Gao, and Guisong Xia.
\newblock {On the Faithfulness of Visual Thinking: Measurement and
  Enhancement}.
\newblock \emph{arXiv preprint arXiv:2510.23482}, 2025{\natexlab{c}}.

\bibitem[Luo et~al.(2025)Luo, Chen, Zheng, Dai, Zou, and
  Tian]{luo2025groundingagent}
Liqin Luo, Guangyao Chen, Xiawu Zheng, Yongxing Dai, Yixiong Zou, and Yonghong
  Tian.
\newblock {Connecting the Dots: Training-Free Visual Grounding via Agentic
  Reasoning}.
\newblock \emph{arXiv preprint arXiv:2511.19516}, 2025.

\bibitem[Ma et~al.(2026)Ma, Zhang, Li, Du, Shen, and Liu]{ma2026med}
Yan Ma, Weiyu Zhang, Tianle Li, Linge Du, Xuyang Shen, and Pengfei Liu.
\newblock {What Does Vision Tool-Use Reinforcement Learning Really Learn?
  Disentangling Tool-Induced and Intrinsic Effects for Crop-and-Zoom}.
\newblock \emph{arXiv preprint arXiv:2602.01334}, 2026.

\bibitem[Man et~al.(2025)Man, Huang, Liu, Sheng, Liu, Gui, Kautz, Wang, and
  Yu]{man2025argus}
Yunze Man, De-An Huang, Guilin Liu, Shiwei Sheng, Shilong Liu, Liang-Yan Gui,
  Jan Kautz, Yu-Xiong Wang, and Zhiding Yu.
\newblock {Argus: Vision-Centric Reasoning with Grounded Chain-of-Thought}.
\newblock \emph{arXiv preprint arXiv:2505.23766}, 2025.

\bibitem[Mao et~al.(2026)Mao, Liu, Meng, Wang, Zhao, Xian, Jiang, Shen, Fang,
  Dai, Zhang, and Fu]{mao2026thinkingonce}
Zhongkuan Mao, Xianjie Liu, Tianyu Meng, Yidong Wang, Wenzhuo Zhao, Ronghao
  Xian, Yao Jiang, Fei Shen, Junfeng Fang, Yong Dai, Yi~Zhang, and Keren Fu.
\newblock {Thinking Once Is Enough: Intermediate-Layer Evidence Routing for
  High-Resolution VQA}.
\newblock \emph{arXiv preprint arXiv:2607.27830}, 2026.

\bibitem[{OpenAI}(2026)]{openaipricing}
{OpenAI}.
\newblock {GPT-6 Luna} model documentation.
\newblock \url{https://developers.openai.com/api/docs/models/gpt-6-luna}, 2026.

\bibitem[Peng et~al.(2026)Peng, Liu, He, Wang, Qi, and
  Liu]{peng2026countercredit}
Kunyu Peng, Junming Liu, Ruiqi He, Qingzhuo Wang, Jianzhong Qi, and Xianhui
  Liu.
\newblock {When Should a VLM Look? Paying Only for Visual Calls That Were
  Needed and Used}.
\newblock \emph{arXiv preprint arXiv:2609.22910}, 2026.

\bibitem[Popa(2026)]{popa2026qguide}
Alin-Ionut Popa.
\newblock {Question-Guided Evidence Acquisition for Multimodal Visual Question
  Answering}.
\newblock \emph{arXiv preprint arXiv:2608.19739}, 2026.

\bibitem[{Qwen Team}(2026)]{qwen38card}
{Qwen Team}.
\newblock Qwen3.8-27b model card.
\newblock \url{https://huggingface.co/Qwen/Qwen3.8-27B}, 2026.

\bibitem[Schaumlöffel et~al.(2026)Schaumlöffel, Vilas, and
  Roig]{schaumloffel2026mechanisms}
Timothy Schaumlöffel, Martina~G. Vilas, and Gemma Roig.
\newblock {Mechanisms of Object Localization in Vision-Language Models}.
\newblock \emph{arXiv preprint arXiv:2605.19792}, 2026.

\bibitem[Schuhmann et~al.(2022)Schuhmann, Beaumont, Vencu, Gordon, Wightman,
  Cherti, Coombes, Katta, Mullis, Wortsman, Schramowski, Kundurthy, Crowson,
  Schmidt, Kaczmarczyk, and Jitsev]{schuhmann2022laion}
Christoph Schuhmann, Romain Beaumont, Richard Vencu, Cade Gordon, Ross
  Wightman, Mehdi Cherti, Theo Coombes, Aarush Katta, Clayton Mullis, Mitchell
  Wortsman, Patrick Schramowski, Srivatsa Kundurthy, Katherine Crowson, Ludwig
  Schmidt, Robert Kaczmarczyk, and Jenia Jitsev.
\newblock {LAION-5B: An open large-scale dataset for training next generation
  image-text models}.
\newblock \emph{arXiv preprint arXiv:2210.08402}, 2022.

\bibitem[Shao et~al.(2024)Shao, Qian, Xiao, Song, Zong, Wang, Liu, and
  Li]{shao2024visualcot}
Hao Shao, Shengju Qian, Han Xiao, Guanglu Song, Zhuofan Zong, Letian Wang,
  Yu~Liu, and Hongsheng Li.
\newblock {Visual CoT: Advancing Multi-Modal Language Models with a
  Comprehensive Dataset and Benchmark for Chain-of-Thought Reasoning}.
\newblock \emph{arXiv preprint arXiv:2403.16999}, 2024.

\bibitem[Shao et~al.(2026)Shao, Yang, Liao, Shen, Yang, and
  Xu]{shao2026textcall}
Jiahao Shao, Yuanbo Yang, Yiyi Liao, Yujun Shen, Ceyuan Yang, and Yinghao Xu.
\newblock {Thinking With Tools, Not With Pixels: Tool Calls as Text Scaffolds
  for Visual Reasoning}.
\newblock \emph{arXiv preprint arXiv:2608.09682}, 2026.

\bibitem[Shen et~al.(2024)Shen, Zhao, Zhao, Xu, Zhang, Zhu, and
  Yin]{shen2024zoomeye}
Haozhan Shen, Kangjia Zhao, Tiancheng Zhao, Ruochen Xu, Zilun Zhang, Mingwei
  Zhu, and Jianwei Yin.
\newblock {ZoomEye: Enhancing Multimodal LLMs with Human-Like Zooming
  Capabilities through Tree-Based Image Exploration}.
\newblock \emph{arXiv preprint arXiv:2411.16044}, 2024.

\bibitem[Shi et~al.(2026)Shi, Gan, and Jiang]{shi2026smallobjects}
Junzhe Shi, Yuan Gan, and Shida Jiang.
\newblock {Why VLMs Miss Small Objects, and When Zooming In Is Safe}.
\newblock \emph{arXiv preprint arXiv:2610.09313}, 2026.

\bibitem[Sun et~al.(2025)Sun, Sun, Peng, and Ye]{sun2025tvc}
Hai-Long Sun, Zhun Sun, Houwen Peng, and Han-Jia Ye.
\newblock {Mitigating Visual Forgetting via Take-along Visual Conditioning for
  Multi-modal Long CoT Reasoning}.
\newblock \emph{arXiv preprint arXiv:2503.13360}, 2025.

\bibitem[Surís et~al.(2023)Surís, Menon, and Vondrick]{suris2023vipergpt}
Dídac Surís, Sachit Menon, and Carl Vondrick.
\newblock {ViperGPT: Visual Inference via Python Execution for Reasoning}.
\newblock \emph{arXiv preprint arXiv:2303.08128}, 2023.

\bibitem[Tao et~al.(2026)Tao, Teng, Fu, Gong, Liu, Xie, Liu, and
  Kong]{tao2026vps}
Xijia Tao, Yihua Teng, Xinyu Fu, Cheng Gong, Ziru Liu, Xudong Xie, Rui Liu, and
  Lingpeng Kong.
\newblock {Visual Parallel Search: Learning to Search High-Resolution Images
  with Parallel Tile Inspection and Adaptive Zoom}.
\newblock \emph{arXiv preprint arXiv:2609.37002}, 2026.

\bibitem[Tiwari et~al.(2026)Tiwari, Naik, Pandey, and
  Sinha]{tiwari2026lookwhere}
Santi~Ram Tiwari, Nihal Naik, Devbrat Pandey, and Nishant Sinha.
\newblock {Look Where It Counts: A Free, Label-Free Visual Evidence Signal for
  Fine-Grained Vision-Language Reasoning}.
\newblock \emph{arXiv preprint arXiv:2609.24244}, 2026.

\bibitem[turboderp(2026)]{exllamav3}
turboderp.
\newblock Exllamav3.
\newblock \url{https://github.com/turboderp-org/exllamav3}, 2026.

\bibitem[Veikherman et~al.(2026)Veikherman, Ventura, Calderon, Zelnik-Manor,
  and Reichart]{veikherman2026encoded}
Anat Veikherman, Mor Ventura, Nitay Calderon, Lihi Zelnik-Manor, and Roi
  Reichart.
\newblock {Encoded but Unused: Bounding the Sources of VLM Errors}.
\newblock \emph{arXiv preprint arXiv:2610.29241}, 2026.

\bibitem[Wang et~al.(2025{\natexlab{a}})Wang, Li, Huang, Wang, Wang, Zhang,
  Zheng, Bai, Kang, Feng, Wang, and Zhang]{wang2025treebench}
Haochen Wang, Xiangtai Li, Zilong Huang, Anran Wang, Jiacong Wang, Tao Zhang,
  Jiani Zheng, Sule Bai, Zijian Kang, Jiashi Feng, Zhuochen Wang, and Zhaoxiang
  Zhang.
\newblock {Traceable Evidence Enhanced Visual Grounded Reasoning: Evaluation
  and Methodology}.
\newblock \emph{arXiv preprint arXiv:2507.07999}, 2025{\natexlab{a}}.

\bibitem[Wang et~al.(2024)Wang, Ding, Zeng, Zhou, Shen, Luo, and
  Tao]{wang2024dc2}
Wenbin Wang, Liang Ding, Minyan Zeng, Xiabin Zhou, Li~Shen, Yong Luo, and
  Dacheng Tao.
\newblock {Divide, Conquer and Combine: A Training-Free Framework for
  High-Resolution Image Perception in Multimodal Large Language Models}.
\newblock \emph{arXiv preprint arXiv:2408.15556}, 2024.

\bibitem[Wang et~al.(2025{\natexlab{b}})Wang, Jing, Ding, Wang, Shen, Luo, Du,
  and Tao]{wang2025rap}
Wenbin Wang, Yongcheng Jing, Liang Ding, Yingjie Wang, Li~Shen, Yong Luo,
  Bo~Du, and Dacheng Tao.
\newblock {Retrieval-Augmented Perception: High-Resolution Image Perception
  Meets Visual RAG}.
\newblock \emph{arXiv preprint arXiv:2503.01222}, 2025{\natexlab{b}}.

\bibitem[Wang et~al.(2026{\natexlab{a}})Wang, Bi, Sun, Shen, Qi, Wang, and
  Huang]{wang2026activescope}
Yajing Wang, Chao Bi, Junshu Sun, Shufan Shen, Zhaobo Qi, Shuhui Wang, and
  Qingming Huang.
\newblock {ActiveScope: Actively Seeking and Correcting Perception for MLLMs}.
\newblock \emph{arXiv preprint arXiv:2606.24292}, 2026{\natexlab{a}}.

\bibitem[Wang et~al.(2026{\natexlab{b}})Wang, Li, Li, Hu, Yang, Yang, Tang, and
  Wei]{wang2026lazymcot}
Yifan Wang, Peiming Li, Shiyu Li, Zhiyuan Hu, Xiaochen Yang, Wenming Yang, Yang
  Tang, and Zheng Wei.
\newblock {Focus When Necessary: Adaptive Routing and Collaborative Grounding
  for Training-Free Visual Grounding}.
\newblock \emph{arXiv preprint arXiv:2606.16158}, 2026{\natexlab{b}}.

\bibitem[Wang et~al.(2026{\natexlab{c}})Wang, Peng, Wei, and
  Lu]{wang2026illusion}
Zhiheng Wang, Bo~Peng, Lai Wei, and Chaochao Lu.
\newblock {The Illusion of Visual Tool-Use: A Causal Audit of Thinking with
  Images}.
\newblock \emph{arXiv preprint arXiv:2608.06270}, 2026{\natexlab{c}}.

\bibitem[Wei et~al.(2026)Wei, He, Lan, Dong, Cai, Li, Zhu, Wang, Kong, Wang,
  Zhang, and Huang]{wei2026zwz}
Lai Wei, Liangbo He, Jun Lan, Lingzhong Dong, Yutong Cai, Siyuan Li, Huijia
  Zhu, Weiqiang Wang, Linghe Kong, Yue Wang, Zhuosheng Zhang, and Weiran Huang.
\newblock {Zooming without Zooming: Region-to-Image Distillation for
  Fine-Grained Multimodal Perception}.
\newblock \emph{arXiv preprint arXiv:2602.11858}, 2026.

\bibitem[Wu and Xie(2023)]{wu2023vstar}
Penghao Wu and Saining Xie.
\newblock {V*: Guided Visual Search as a Core Mechanism in Multimodal LLMs}.
\newblock \emph{arXiv preprint arXiv:2312.14135}, 2023.

\bibitem[Xiao et~al.(2023)Xiao, Wu, Xu, Dai, Hu, Lu, Zeng, Liu, and
  Yuan]{xiao2023florence2}
Bin Xiao, Haiping Wu, Weijian Xu, Xiyang Dai, Houdong Hu, Yumao Lu, Michael
  Zeng, Ce~Liu, and Lu~Yuan.
\newblock {Florence-2: Advancing a Unified Representation for a Variety of
  Vision Tasks}.
\newblock \emph{arXiv preprint arXiv:2311.06242}, 2023.

\bibitem[Xu et~al.(2026)Xu, Cheng, Ji, Zhang, Zeng, Yu, and Ma]{xu2026aphanta}
Hengyuan Xu, Wei Cheng, Yumeng Ji, Xuanyang Zhang, Xianfang Zeng, Gang Yu, and
  Xingjun Ma.
\newblock {Aphanta: Diagnosing Task-Aligned Image-Edited Intermediates for
  Multimodal Reasoning}.
\newblock \emph{arXiv preprint arXiv:2608.26993}, 2026.

\bibitem[Yang et~al.(2023{\natexlab{a}})Yang, Zhang, Li, Zou, Li, and
  Gao]{yang2023som}
Jianwei Yang, Hao Zhang, Feng Li, Xueyan Zou, Chunyuan Li, and Jianfeng Gao.
\newblock {Set-of-Mark Prompting Unleashes Extraordinary Visual Grounding in
  GPT-4V}.
\newblock \emph{arXiv preprint arXiv:2310.11441}, 2023{\natexlab{a}}.

\bibitem[Yang et~al.(2023{\natexlab{b}})Yang, Li, Wang, Lin, Azarnasab, Ahmed,
  Liu, Liu, Zeng, and Wang]{yang2023mmreact}
Zhengyuan Yang, Linjie Li, Jianfeng Wang, Kevin Lin, Ehsan Azarnasab, Faisal
  Ahmed, Zicheng Liu, Ce~Liu, Michael Zeng, and Lijuan Wang.
\newblock {MM-REACT: Prompting ChatGPT for Multimodal Reasoning and Action}.
\newblock \emph{arXiv preprint arXiv:2303.11381}, 2023{\natexlab{b}}.

\bibitem[Yu et~al.(2025)Yu, Guan, and Gu]{yu2025zoomrefine}
Xuan Yu, Dayan Guan, and Yanfeng Gu.
\newblock {Zoom-Refine: Boosting High-Resolution Multimodal Understanding via
  Localized Zoom and Self-Refinement}.
\newblock \emph{arXiv preprint arXiv:2506.01663}, 2025.

\bibitem[Yuan et~al.(2026{\natexlab{a}})Yuan, Li, Zhang, and
  Wei]{yuan2026reframe}
Haozhi Yuan, Handong Li, Yifan Zhang, and Qianshan Wei.
\newblock {Reframe: Observation-Aligned Multi-Teacher On-Policy Distillation
  for Agentic Visual Reasoning}.
\newblock \emph{arXiv preprint arXiv:2611.12886}, 2026{\natexlab{a}}.

\bibitem[Yuan et~al.(2026{\natexlab{b}})Yuan, Lou, Yu, Lin, Sun, Han, and
  Lu]{yuan2026visionopd}
Qianhao Yuan, Jie Lou, Xing Yu, Hongyu Lin, Le~Sun, Xianpei Han, and Yaojie Lu.
\newblock {Vision-OPD: Learning to See Fine Details for Multimodal LLMs via
  On-Policy Self-Distillation}.
\newblock \emph{arXiv preprint arXiv:2605.18740}, 2026{\natexlab{b}}.

\bibitem[Zhang et~al.(2026{\natexlab{a}})Zhang, Martin, Yan, Sun, Li, Durme,
  Yates, Kriz, and Walden]{zhang2026sinks}
Dengjia Zhang, Alexander Martin, Pengyu Yan, Xihan Sun, Jiaqi Li, Benjamin~Van
  Durme, Andrew Yates, Reno Kriz, and William Walden.
\newblock {Attention Sinks in VLMs Are Borrowed, Not Seen}.
\newblock \emph{arXiv preprint arXiv:2610.15855}, 2026{\natexlab{a}}.

\bibitem[Zhang et~al.(2025)Zhang, Khayatkhoei, Chhikara, and
  Ilievski]{zhang2025vicrop}
Jiarui Zhang, Mahyar Khayatkhoei, Prateek Chhikara, and Filip Ilievski.
\newblock {MLLMs Know Where to Look: Training-free Perception of Small Visual
  Details with Multimodal LLMs}.
\newblock \emph{arXiv preprint arXiv:2502.17422}, 2025.

\bibitem[Zhang et~al.(2026{\natexlab{b}})Zhang, Sun, Zhao, Sun, Chen, Ji, Chen,
  and Ji]{zhang2026lookondemand}
Yang Zhang, Xiaoshuai Sun, Rui Zhao, Wujin Sun, Yidong Chen, Jiayi Ji, Qian
  Chen, and Rongrong Ji.
\newblock {Look on Demand: A Cognitive Scheduling Framework for Visual Evidence
  Acquisition in Multimodal Reasoning}.
\newblock \emph{arXiv preprint arXiv:2605.28160}, 2026{\natexlab{b}}.

\bibitem[Zhao et~al.(2026)Zhao, Tan, Sheng, Chen, Liu, Wu, Gong, Chu, and
  Yu]{zhao2026lfpc}
Xuanpu Zhao, Zhentao Tan, Dianmo Sheng, Tianxiang Chen, Yao Liu, Yue Wu, Tao
  Gong, Qi~Chu, and Nenghai Yu.
\newblock {Learning to Focus and Precise Cropping: A Reinforcement Learning
  Framework with Information Gaps and Grounding Loss for MLLMs}.
\newblock \emph{arXiv preprint arXiv:2603.27494}, 2026.

\bibitem[Zheng et~al.(2025)Zheng, Yang, Hong, Zhao, Xu, Yang, Shen, and
  Yu]{zheng2025deepeyes}
Ziwei Zheng, Michael Yang, Jack Hong, Chenxiao Zhao, Guohai Xu, Le~Yang, Chao
  Shen, and Xing Yu.
\newblock {DeepEyes: Incentivizing "Thinking with Images" via Reinforcement
  Learning}.
\newblock \emph{arXiv preprint arXiv:2505.14362}, 2025.

\end{thebibliography}

\appendix
\section{Preregistration, locks and deviations}
\label{app:deviations}

\paragraph{Study 1.}
\begin{itemize}[nosep]
  \item Preregistered 2026-08-09 and approved 2026-10-25, together with a black-image amendment recorded before any replay call.
  \item Lock digest \nolinkurl{a560757ef916e9254b10ae7dff261ab5f2efd6ed305626c52dd4a62221561907}.
  \item Deviation: the harness's two-hour limit stopped the planner server. The three failed calls were re-run before any outcome was viewed, with a sensitivity analysis (\S\ref{sec:study1}).
  \item Hypotheses are numbered from H6 because H1--H5 belong to the exploratory hypothesis register of the earlier pilot, which locked no hypothesis.
  \item Study~1 sent every image labelled as PNG, whatever its format; Study~2 sends each image with its true media type.
\end{itemize}

\paragraph{Study 2.}
\begin{itemize}
  \item Preregistration finalized 2026-11-05. Lock digest \nolinkurl{1ce867fd38fc738c003ba2492320478eacb96d02d25fbc2cf0ed87a6b1125aa5}. Two earlier locks were superseded before any main-phase call.
  \item \textbf{Deviations found in the pre-lock smoke run,} disclosed in the preregistration:
  \begin{itemize}[nosep]
    \item GPT-6 Luna rejects a temperature parameter, so its self-consistency samples use the model's default sampling.
    \item Luna rejects images above 30,000 patches. One ZoomBench item (12,500$\times$5,000 pixels) is downscaled for Luna only, and every resize is counted.
  \end{itemize}
  \item \textbf{Deviation during the run: Gemma's compute cap.} On 2026-11-08 Gemma's GPU-hour cap was raised from 90 to 150, with the author's approval and before any accuracy was viewed.
  \begin{itemize}[nosep]
    \item Reason: in greedy decoding, Gemma's thinking falls into repetition loops that run to the 8,192-token cap on a few percent of answers. These answers take most of the compute.
    \item The re-lock (digest \nolinkurl{19a510b3516fde5e7f3971f8ca2dab84570ce36d9e6208d735a8a1dccc0115f0}) changes only that number. The item manifest is byte-identical, and so are the condition orders, seeds, prompts and every other cap.
    \item No loop-stopping rule was added mid-run.
  \end{itemize}
  \item \textbf{Outage re-runs.} As preregistered, the 13 Luna answer calls that failed with infrastructure errors (HTTP 5xx, a Cloudflare 520, connection timeouts) were re-run through the locked runner on 2026-11-11, after the first \texttt{analyze} had been run and drafted from; they cost under \$0.01. The analysis was then repeated and is the one reported. Scoring the 13 calls incorrect instead (the first analysis, kept as \nolinkurl{analysis_before_outage_reruns.json}) changes one decision, Luna's TreeBench H10, from inconclusive to falsified, and leaves H13 falsified. One content-policy refusal (TreeBench, \cond{bbox\_only}) is not an outage and stays scored incorrect.
  \item \textbf{Gemma's \nolinkurl{zoombench:308}.} Its selected-crop call was in flight when the run was stopped for the cap re-lock on 2026-11-08. It was re-issued on restart, found two server audits for one tag, failed the one-audit check, and is scored incorrect.
  \item \textbf{Implementation details fixed before the lock,} disclosed in the decision log: every multiple-choice item ends with ZoomBench's own letter instruction; TreeBench option letters are parsed from the displayed option string, because its per-letter fields disagree with it on 6 items; the smoke rows (\nolinkurl{zoombench:590}, \nolinkurl{treebench:83}) are drawn from the evaluated sets.
  \item \textbf{Post-hoc analyses,} labelled in the text: the H13 sensitivity table, complete-case contrasts, label-echo rates, magnification, and Qwen3.8's resize counts (\nolinkurl{paper_audit_supplement.py}, \nolinkurl{supplement.json}).
\end{itemize}

\paragraph{Study 2b.}
\begin{itemize}
  \item Added after Study~2's results, at an independent reviewer's request. Preregistered in \nolinkurl{pre-registration-study2b.md} and locked on 2026-11-11 before any Study~2b call (digest \nolinkurl{446133aed1d414704948879a02c75445ba74201feedd404f7ce5092f3af26d73}).
  \item \textbf{Amendment before any Part~(a) main-phase call.} Part~(a)'s smoke run showed that Luna does not reason before its tool call, so Part~(a) moved to Qwen3.8, replaying its visible thinking as assistant text. The amendment is appended to the same preregistration and has its own lock (digest \nolinkurl{6d6676e308a7af324b3ddb6def0ba1de67d83d735a4b9cac767f65e6e3306655}). Part~(a$'$) ran on the RTX 4090 behind a feasibility gate fixed before its first call: the same Qwen3.8 5.00bpw snapshot as Study~2; ExLlamaV3 kernels for the 4090's architecture; and at least 1~GB of free memory on the largest ZoomBench image (capped at 4.19 megapixels) with thinking on. The gate passed with a peak of 22,829 of 24,564~MiB.
  \item \textbf{Smoke gate re-run for one outage call in Part~(b).} One Part~(b) call failed with an HTTP 520 error and was re-run under the outage rule. Code added for Part~(a$'$) had changed the runner after Part~(b)'s main run began, so the smoke gate was re-run under the new code (passed) before the re-run. The code Part~(b)'s main run used was not kept and cannot be diffed; since then, every lock, gate and launch stores a code snapshot. The runner's implementation hash also differed between the Part~(a) smoke run and the Part~(b) smoke run, two minutes apart, because the runner was edited between them. Study~2's code is recoverable: all 16 of its locked implementation hashes match files in the first snapshot.
  \item In Part~(a$'$), 5 of 844 localization turns ended without a tool call. That is model behavior, so those items are scored incorrect in every replayed condition, as registered.
  \item Part~(b)'s grounding rule (Florence-2 phrase grounding of the query without its leading ``zoom in on'', first box) was chosen on a five-item check of two Florence modes before the lock; no accuracy was involved.
\end{itemize}

\paragraph{Study 3.}
\begin{itemize}
  \item Preregistered 2026-11-08 in \nolinkurl{pre-registration-mechanism.md} and frozen 2026-11-11; its SHA-256 (\nolinkurl{95f797fda159d0a6dcdb30271a94c9ce92dd829842ccd7300aa545d049db561c}) is recorded in Part~A's locked plan. Part~B's implementation rules (B1--B10) are in \nolinkurl{pre-registration-mechanism-partB.md}, written before any Part~B forward pass; the frozen document was not edited.
  \item \textbf{Part~A lock} \nolinkurl{22ba6bf93f19484cddee858b29d30d48dac0696e73e773a90c2f379063664692} (2026-11-11), built on Study~2's cap re-lock. Every rebuilt \cond{full\_image} and \cond{oracle\_crop} matched Study~2's image hashes. The analysis code was written before any Study~2 or Study~3 accuracy was computed and was unchanged when it ran.
  \item \textbf{Part~B lock} \nolinkurl{81e25188899108ee384d81daf1c54c97ef46ad8f999d75aa032c2f9616da56ab}. It supersedes lock \nolinkurl{20e99ece73c42ecf92e2a041a84a760dcf89d966a3f91084f10dde169fd465e2}, whose smoke gate failed on the steering check (\S\ref{sec:study3}); no calibration or evaluation pass had run, and the superseded lock and its smoke run are kept.
  \item \textbf{Code.} The Gemma@280 and Luna arms ran the code of snapshot \nolinkurl{7fd38bc8}, taken in flight, whose Part~A implementation hashes match their smoke gate and run headers; Gemma@1120, Qwen3.8 and Part~B's calibration and evaluation ran under \nolinkurl{806120b9}, which adds Part~B's module and tests and the Study~2b normalization fix. Part~A's 17 implementation hashes are identical in both and were re-checked at each arm's launch.
  \item \textbf{Analyses.} Part~A: \nolinkurl{output/mechanism_run_20261111/analysis.json}, SHA-256 \nolinkurl{9171b0eb4ec443729cf23efef97f3f4bdbc2073d8970a6d8d6fbce9cb288f39b} (30,384 rows). Part~B: \nolinkurl{output/mechanism_whitebox_run_20261111/analysis.json}, SHA-256 \nolinkurl{7b91567542df494e2e863eca743562b4fcecc3dfb0150c10144faebc7a351cd6}.
  \item Deviations and post-hoc choices are listed at the end of \S\ref{sec:study3}.
\end{itemize}

\section{Compute}
\label{app:compute}
\begin{itemize}[nosep]
  \item Study 1: about 2.8 GPU-hours on one RTX 5090 (planner) and one RTX 4090 (grounder).
  \item Study 2: Gemma-4-31B 92.1 planner GPU-hours (cap 150) and Qwen3.8-27B 37.1 (cap 90), each on the RTX 5090. Grounders ran on the RTX 4090, concurrently with the planner stages; \cond{grounder\_alone} took 0.37 (Qwen2.5-VL-7B) and 0.33 (Qwen3-VL-8B) GPU-hours, and in-pipeline grounder calls were not timed separately. GPT-6 Luna cost \$21.75 (cap \$60), including the outage re-runs.
  \item Study 2b: Florence-2 grounding about 0.25 GPU-hours and Qwen3.8 8.5 planner GPU-hours (cap 20), both on the RTX 4090. Luna cost \$3.60 for Part~(b), smoke runs included (projected at about \$5; no USD cap was registered for Part~(b)), and \$0.03 for Part~(a)'s smoke run.
  \item Study 3: Part~A Gemma@280 15.9 planner GPU-hours (cap 40), Gemma@1120 31.4 (cap 85) and Qwen3.8 8.3 (cap 20), all on the RTX 5090, summed from the records; Luna cost \$6.05 (cap \$20). Part~B (Qwen2.5-VL-7B) took 1.7 GPU-hours (cap 25) on the RTX 4090.
\end{itemize}

\section{Prompts and tool schema}
\label{app:prompts}
Verbatim from the Study 2 lock. The prompts' SHA-256 hashes in \texttt{plan.json} match the strings below. The system prompt refers to the tool as \texttt{extract\_roi}; the registered schema names it \texttt{extract\_roi\_single\_pass}. This mismatch is as run, in both studies. The system prompt was written for an earlier document-QA harness and asks for short, unformatted answers; it is identical across conditions.

\paragraph{Tool-use system prompt (localization and replay turns).}
\begin{quote}\small\ttfamily\raggedright
You are a visual reasoning assistant for image-based questions. Use extract\_roi exactly once on the single most informative region, then answer. When you respond to the user (after tools or without them), output only the answer itself. Rules for that final message: plain text only — no markdown, no bold, no bullets, no labels such as 'Answer:', 'The result is...', or 'The [answer] is...'. Do not wrap the answer in a sentence; do not add a leading or trailing explanation. Prefer the shortest correct form: a lone number, date, name, span of text, or yes/no as appropriate. Match wording and casing from the document when you read text from it; otherwise use natural, compact wording. If the question asks for one fact, reply with that fact alone (no period at the end unless it is part of the answer).
\end{quote}

\paragraph{Direct system prompt.}
The same text, with the second sentence replaced by ``Reason from the image without tools.''

\paragraph{Tool schema.}
\begin{quote}\small\ttfamily\raggedright
\{"type": "function", "function": \{"name": "extract\_roi\_single\_pass", "description": "Extract a zoomed-in region of interest from the image.", "strict": true, "parameters": \{"type": "object", "properties": \{"prompt": \{"type": "string", "description": "Describe the specific region to extract."\}\}, "required": ["prompt"], "additionalProperties": false\}\}\}
\end{quote}

\paragraph{Tool texts.}\begingroup\raggedright
\texttt{ROI image returned.} (image conditions) and \texttt{[Image output skipped]} (\cond{scaffold\_only}). The user turn is the question, followed for multiple-choice items by \texttt{Answer with the option's letter from the given choices.} when the item does not already end with it.\par\endgroup

\section{Study 1: contrast statistics, descriptives and execution}
\label{app:study1-details}

\paragraph{Contrast statistics.} In the primary stratum, selected $-$ full is $+0.259$, 95\% CI $[0.141, 0.376]$, discordant pairs 27/5, Holm $p=1.1\times10^{-4}$; selected $-$ shifted is $+0.329$, CI $[0.212, 0.447]$, discordant pairs 31/3, Holm $p=1.5\times10^{-6}$. In the registered secondary family, the selected crop beats the black image by $+0.294$ (CI $[0.188, 0.400]$, discordant pairs 27/2, Holm $p=3.2\times10^{-6}$), and the black image equals the direct reference ($0.000$ $[-0.094, 0.094]$, 9/9, Holm $p=1$).

\paragraph{Registered descriptives.}
These were computed at revision from the run's raw records (\nolinkurl{registered_descriptives_20261111.json}); in the attribute stratum:
\begin{itemize}[nosep]
  \item Localization took a median of 6.4\,s (IQR 5.7--8.3) with one grounder call per item, and no item failed.
  \item The selected box covers a median 0.14\% of the image (IQR 0.06--0.40\%). It overlaps V$^*$'s ground-truth box with IoU $\ge 0.5$ on 40\% of items and IoU $< 0.1$ on another 40\%. V$^*$'s targets are tiny, so the padded crop can contain the target even at low IoU.
  \item The shifted box has the same size by construction, never overlaps the selected box (IoU 0 on every item), and needed no fallback.
  \item Answer latency was lowest for the selected crop (median 2.1\,s, against 3.3\,s for the full image and 4.9--5.2\,s for the black and shifted returns), consistent with the extra tool calls those returns provoke.
\end{itemize}

\paragraph{Execution disclosures.}
\begin{itemize}[nosep]
  \item One item (\texttt{vstar:189}, relative position) failed localization: the planner answered without calling the tool. Its replays score incorrect, as registered.
  \item A harness time limit stopped the planner server mid-run. Three answer calls for one relative-position item failed with connection errors. They were re-run before any outcome was viewed.
  \item One of the three re-runs failed an audit check and remains scored incorrect.
  \item Scoring all three outage records incorrect changes no decision.
\end{itemize}

\section{Study 2: execution, descriptive analyses and further contrasts}
\label{app:study2-details}

\paragraph{Provenance.} All registered numbers in Study~2 come from \nolinkurl{output/paper_audit_run_20261105/analysis.json}, written by the locked \texttt{analyze} command on 2026-11-11 after every main-phase attempt was terminal and the 13 outage calls had been re-run (Appendix~\ref{app:deviations}). The same command had run once before, ahead of the outage re-runs; that earlier output is kept, and Appendix~\ref{app:deviations} reports the one decision the re-runs changed. Post-hoc analyses come from \nolinkurl{supplement.json} in the same directory and are labelled as such. Each contrast is reported as the paired difference, its 95\% bootstrap interval, the discordant pairs and the Holm-adjusted exact McNemar $p$.

\paragraph{Scale and compute.} Per planner, each item takes 14 calls (localization, nine replays, direct and three self-consistency samples), plus the subset and second-grounder calls: about 22,000 planner calls. Caps were fixed in the lock: GPU-hours for the local planners, and \$60 for the API planner. Gemma's cap was raised once, as a disclosed deviation (Appendix~\ref{app:deviations}). Gemma used 92.1 planner GPU-hours of its 150-hour cap and Qwen3.8 37.1 of 90; Luna cost \$21.75 of its \$60 cap, including the re-runs. Grounder calls inside the pipeline ran concurrently on the second GPU and were not timed separately; \cond{grounder\_alone} took 0.37 and 0.33 GPU-hours. Mean planner time per ZoomBench replay is 9--17 seconds for Gemma, 3--8 for Qwen3.8 and 3--6 for Luna; Luna's ZoomBench cell cost \$12.54 under the primary grounder.

\paragraph{Localization failures and failed calls.} Localization failures are scored incorrect under intention-to-treat: Gemma has 21 of 1,181 items under the primary grounder and 22 under the second, Qwen3.8 11 under each, and Luna none. Luna had 14 failed answer calls. Thirteen were infrastructure outages (HTTP 5xx, a Cloudflare 520 and connection timeouts); as preregistered, they were re-run and the analysis repeated. One was a content-policy refusal of a \cond{bbox\_only} request on TreeBench and stays scored incorrect. Scoring the 13 outages incorrect instead changes one decision, Luna's TreeBench H10, from inconclusive to falsified ($+0.033$ vs.\ $+0.030$). Gemma's \nolinkurl{zoombench:308} selected-crop call was in flight when the cap re-lock stopped the run; it was re-issued, failed the one-audit check, and is scored incorrect. In the end-to-end subset, Gemma and Qwen3.8 each have 4 runs that broke the single-call protocol (no call, a wrong tool name, or more than two turns); they are scored incorrect.

\paragraph{Token-cap loops and re-requests.} Answers cut at the 8,192-token cap number 369 for Gemma (primary-grounder run) and 122 (second-grounder conditions), spread across conditions; these are greedy repetition loops in its thinking. Qwen3.8 has 3 in total and Luna none. Re-request tool calls, where the planner asks for another crop instead of answering, are scored incorrect. Gemma made 299 in the primary run, mostly after shifted (137) and black (123) returns, as in Study~1. Qwen3.8 made 651, spread more widely: on ZoomBench, 136 after \cond{bbox\_only}, 84 after shifted, 75 after the full image and 68 after black. Luna made 70, mostly after \cond{label\_only} (45). Table~\ref{tab:complete-case} reports every ZoomBench contrast over items where both conditions were answered.

\paragraph{Resolution actually seen.} According to its own audit records, Qwen3.8's server shrank 106 of 844 ZoomBench base images and 11 of 337 TreeBench images by more than 5\% of their area to meet its 4.19-megapixel cap; the rest it saw at native resolution. One ZoomBench image (12,500$\times$5,000 pixels) exceeds Luna's patch limit and was downscaled on every Luna call that sent it.

\paragraph{Full ZoomBench pixel contrasts (H7), primary grounder.} Gemma: selected $-$ full $+0.153$ $[0.120, 0.186]$, discordant pairs 178/49, Holm $p=2.2\times10^{-18}$; selected $-$ shifted $+0.226$; selected $-$ black $+0.204$. Qwen3.8: selected $-$ full $+0.172$ $[0.140, 0.204]$, 179/34, Holm $p=5.7\times10^{-25}$; shifted $+0.184$; black $+0.171$. Luna: selected $-$ full $+0.072$ $[0.043, 0.101]$, 111/50, Holm $p=3.4\times10^{-6}$; shifted $+0.084$; black $+0.069$.

\paragraph{Locality (H12).} On TreeBench, selected $-$ full is not larger for single-box than for multi-box items in any cell. For Gemma the difference runs in the opposite direction ($-0.074$ $[-0.164, 0.017]$); for Qwen3.8 and Luna it is near zero.

\paragraph{Registered descriptive analyses.} Accuracy conditional on parse leaves every ZoomBench contrast in \S\ref{sec:study2-results} with the same sign; for Qwen3.8 it narrows the full-image deficit (0.608 against 0.618 direct). On ZoomBench the selected crop beats \cond{grounder\_alone} by $+0.128$ (Gemma), $+0.259$ (Qwen3.8) and $+0.224$ (Luna); the grounder alone scores 0.461, and Gemma's direct answer (0.430) is below it. The frozen pipeline spends two planner calls and one grounder call per answer. At an equal call budget, against three self-consistency samples of the direct answer (\cond{direct\_sc3}), the selected crop gains $+0.132$, $+0.090$ and $+0.076$ on ZoomBench; on TreeBench, under the primary grounder, the difference is within $\pm 0.027$. On the 211-item ZoomBench subset, the natural end-to-end single-crop run differs from the frozen selected crop by $-0.014$, $+0.005$ and $-0.028$, none significant, with intervals that allow drift of up to about 8 points. \cond{scaffold\_plus\_crop}, which restores the unredacted call arguments, is the direct check on redaction: it differs from the selected crop by $-0.033$ to $0.000$ on ZoomBench. On the 84-item TreeBench subset the intervals are wider (Luna: $-0.060$ $[-0.143, 0.024]$). The second grounder replicates: Qwen3-VL-8B gives the same ZoomBench verdicts for H7, H8 and H10 in every planner, and changes only Luna's H9 and H11, both from falsified to inconclusive. Its selected crop has different dimensions from the primary grounder's on 7--8\% of items.

\paragraph{Study 2b (a): execution.} In the Study~2b smoke run Luna reported zero reasoning tokens, and across Study~2 its localization turns have a median of 44 output tokens (p90 58), about the size of the call itself; for Luna, therefore, \cond{scaffold\_only} already contains everything it produced before the call. Qwen3.8 thought before acting on all 844 re-run localization turns (median 249 characters of thinking) and issued the tool call on 839. On the other 5 items it stopped without calling the tool, and those items are scored incorrect in every replayed condition. The re-run produced the same query as Study~2 on 74\% of items: the run moved from the RTX 5090 to the RTX 4090, and greedy decoding is not bit-identical across GPUs. The registered descriptives agree with the main result: the query-only scaffold scores $-1.3$ [$-3.8$, 1.3] against direct, and the oracle crop alone $+10.5$ [7.5, 13.6].

\paragraph{Study 2b (b): Florence-2 execution and further contrasts.} Florence-2 grounded all 1,181 items. One answer call failed with a server error and was re-run; the original was scored incorrect and so was the re-run, so the outage sensitivity analysis is identical. On ZoomBench its boxes overlap the target about as well as Qwen2.5-VL's (median IoU 0.54 vs 0.59; IoU below 0.1 on 30\% vs 29\% of items); on TreeBench they are worse (0.10 vs 0.18; 50\% vs 38\%). Florence-2 returns the first phrase it grounds, which is never Luna's whole query but is a substring of it on 99.4\% of items (post hoc). Its crops deliver a median of 2.1$\times$ (IQR 1.1--4.4) pixels per native pixel on ZoomBench, against 3.0$\times$ (1.6--7.1) for Qwen2.5-VL (post hoc). The box and label alone again add nothing over answering directly ($-0.9$ [$-3.4$, 1.5] and $-1.8$ [$-4.4$, 0.8]). On TreeBench the Florence-2 crop does not differ from the full image ($-2.4$ [$-7.7$, 3.0]), and the oracle crop beats Florence-2's by 10.8 points [3.0, 18.6] where Florence-2's box misses and 5.9 [0.6, 11.8] where it hits.

\section{Study 3: execution, deviations and further analyses}
\label{app:study3-details}

\paragraph{Scale.}
Part~A made 22,788 planner calls: 5,064 for each six-condition arm and 7,596 for Gemma@1120. Summed from the records, they took 15.9 GPU-hours for Gemma@280 (cap 40), 31.4 for Gemma@1120 (cap 85) and 8.3 for Qwen3.8 (cap 20), and Luna cost \$6.05 (cap \$20). Part~B took 1.7 GPU-hours (cap 25). The study's registered total cap was 170 GPU-hours.

\paragraph{Execution.}
\begin{itemize}[nosep]
  \item \textbf{Histories.} Study~2's localization turn failed on 4 items for Gemma and 7 for Qwen3.8, and on none for Luna. Those items' records (24 for Gemma@280, 32 for Gemma@1120, 42 for Qwen3.8) are scored incorrect without a call, as are their Study~2 anchors.
  \item \textbf{Outages.} Six answer calls hit infrastructure failures and were re-run under Study~2's outage rule: five Luna calls (HTTP 500 and 520) and one Gemma@1120 call in flight when the machine rebooted. Scoring the originals incorrect instead moves three Luna accuracies by at most 0.002 and changes no decision.
  \item \textbf{Loops and re-requests.} Gemma's answers reach the token cap on 2.0--3.6\% of rows per condition, spread evenly; Qwen3.8 and Luna never do. Re-request tool calls are scored incorrect and are concentrated after the full image: Qwen3.8 75 (against 26 after \cond{boxed\_full} and 3 after \cond{distractor\_set}), Gemma@1120 32, Gemma@280 16 and Luna 1.
\end{itemize}

\paragraph{Per-ordering shares.}
The two orderings disagree on all three of Qwen3.8's shares:
\begin{itemize}[nosep]
  \item pointer: A $+0.051$, B $-0.009$, A $-$ B $+0.060$ $[0.033, 0.089]$;
  \item clutter: A $+0.028$, B $-0.008$, A $-$ B $+0.037$ $[0.006, 0.069]$;
  \item resolution: A $+0.086$, B $+0.184$, A $-$ B $-0.097$ $[-0.129, -0.065]$.
\end{itemize}
Averaged over the two orderings (a partial Shapley value, two of six orders), resolution is $+0.129$, $+0.139$, $+0.135$ and $+0.086$ for the four arms, the pointer $+0.008$ to $+0.021$, and clutter $-0.003$ to $+0.010$.

\paragraph{Part~B's evidence readout.}
The registered evidence readout is uninformative. Its chance threshold $\tau$, the 95th percentile of shifted-region scores on calibration, saturated at its maximum of 1.0 at both budgets. Its evidence-positive split cannot be interpreted, and it is not used.

\paragraph{Deviations and post-hoc choices.}
\begin{itemize}[nosep]
  \item \textbf{Start timing.} Part~A started before Study~2 was terminal (\S\ref{sec:study3}).
  \item \textbf{Pre-lock amendments to Part~A}, made before any Study~3 call:
  \begin{itemize}[nosep]
    \item each arm's evidence images take its Study~2 planner's evidence size, so that they match the reused anchors pixel for pixel (the sizes differ from the oracle crop's on 92--102 items per planner);
    \item failed Study~2 histories are scored incorrect, as their anchors are;
    \item the distractor and drawing rules were specified;
    \item the smoke set became one row, because Study~2's largest image is also its largest counting item.
  \end{itemize}
  \item \textbf{Analysis choices fixed in code before any Study~3 or Study~2 accuracy:} the bootstrap seed, the two-sided rule for H17, and the decision rules for H18a--c.
  \item \textbf{Part~B amendments}, fixed before any Part~B pass:
  \begin{itemize}[nosep]
    \item The registered evidence readout ranked the gold option's first token, which cannot work on ZoomBench, where options often share a prefix. It was replaced by a VELens-style score on each option's distinguishing tokens \citep{veikherman2026encoded}.
    \item The smoke gate's steering check was relaxed from every item to at least one item per budget, after one smoke item's single target token moved the logits by less than bf16 resolution. The first lock and its smoke run are kept.
    \item The registered LLM-residual patching sweep was not run.
  \end{itemize}
  \item \textbf{Outages.} The six outage calls were re-run under Study~2's rule. The one interrupted by a reboot had no response to score. Its orphaned request records were moved aside, not deleted, so the re-issued call would not trip the one-audit check. In Study~2's planned stop, the same check led us to score a call incorrect.
\end{itemize}

\end{document}